\documentclass[10pt,twocolumn,letterpaper]{article}

\PassOptionsToPackage{table}{xcolor}
\usepackage{cvpr}

\usepackage{cuted}
\usepackage{xcolor}
\usepackage{booktabs}
\usepackage{siunitx}
\usepackage{multirow}
\usepackage{array}
\usepackage{currfile}
\usepackage{caption}
\usepackage{tcolorbox}
\usepackage{algorithm}
\usepackage{algpseudocode}
\algrenewcommand{\algorithmicrequire}{\textbf{Input:}}
\algrenewcommand{\algorithmicensure}{\textbf{Output:}}
\algrenewcommand{\alglinenumber}[1]{\scriptsize\color{venuegray}#1:}

\definecolor{cvprhead}{RGB}{238,243,248}
\definecolor{cvprours}{RGB}{222,236,246}
\definecolor{venuegray}{RGB}{100,100,100}

\usepackage{needspace}
\usepackage[protrusion=true,expansion=false]{microtype}
\makeatletter

\newcommand{\mainbodyparagraphs}{%
  \renewcommand{\paragraph}{\@startsection{paragraph}{4}{\z@}%
    {12pt plus 1pt minus 1pt}{-1em}{\normalfont\normalsize\bfseries}}}
\makeatother

\newcommand{\maintablestyle}{%
  \fontsize{8.5}{10}\selectfont
  \renewcommand{\arraystretch}{1.16}%
  \setlength{\heavyrulewidth}{0.7pt}%
  \setlength{\lightrulewidth}{0.35pt}%
  \setlength{\aboverulesep}{2pt}%
  \setlength{\belowrulesep}{2pt}%
}

\providecommand{\mainref}[1]{\ref{#1}}

\usepackage{placeins}

\definecolor{cvprblue}{rgb}{0.21,0.49,0.74}
\usepackage[pagebackref,breaklinks,colorlinks,allcolors=cvprblue]{hyperref}
\usepackage{bookmark}
\hypersetup{pdftitle={Erasing the Haunt: Explicit Effect Attribution for Object Removal},pdfauthor={}}

\definecolor{hauntteal}{RGB}{27,112,121}
\definecolor{hauntblue}{RGB}{54,91,170}
\definecolor{hauntviolet}{RGB}{112,68,145}
\def\confName{CVPR}
\def\confYear{2027}

\title{Erasing the Haunt: Explicit Effect Attribution for Object Removal}
\author{%
Waikit Xiu\textsuperscript{1,2} \enspace
Qiang Lu\textsuperscript{3} \enspace
Junbiao Chen\textsuperscript{3} \enspace
Ziyu Lin\textsuperscript{4} \quad 
Zhiwei Chen\textsuperscript{1} \enspace
Xiying Li\textsuperscript{3}\enspace
Xinhu Zheng \textsuperscript{1} \thanks{Corresponding author.}\\[2pt]
\textsuperscript{1}The Hong Kong University of Science and Technology(Guangzhou)\qquad \\
\textsuperscript{2}The University of Hong Kong \qquad 
\textsuperscript{3}Sun Yat-sen University \qquad
\textsuperscript{4}Tsinghua University \\
}

\newcommand{\suppref}[1]{the supplementary material}
\preCutedStrip{\vskip-24pt}

\ExplSyntaxOn
\NewDocumentCommand{\eeagradienttitle}{}
  {
    \int_zero:N \l_tmpa_int
    \str_map_inline:nn {Erasing~the~Haunt:~Explicit~Effect~Attribution~for~Object~Removal}
      {
        \int_incr:N \l_tmpa_int
        \str_if_eq:nnTF {##1} { ~ }
          { \c_space_tl }
          { \exp_args:Nx \color {hauntblue!\int_eval:n{100-\l_tmpa_int}!hauntviolet} ##1 }
      }
  }
\ExplSyntaxOff

\begin{document}
\makeatletter
\def\@title{\mbox{\llap{\smash{\raisebox{-8pt}{\includegraphics[width=31pt]{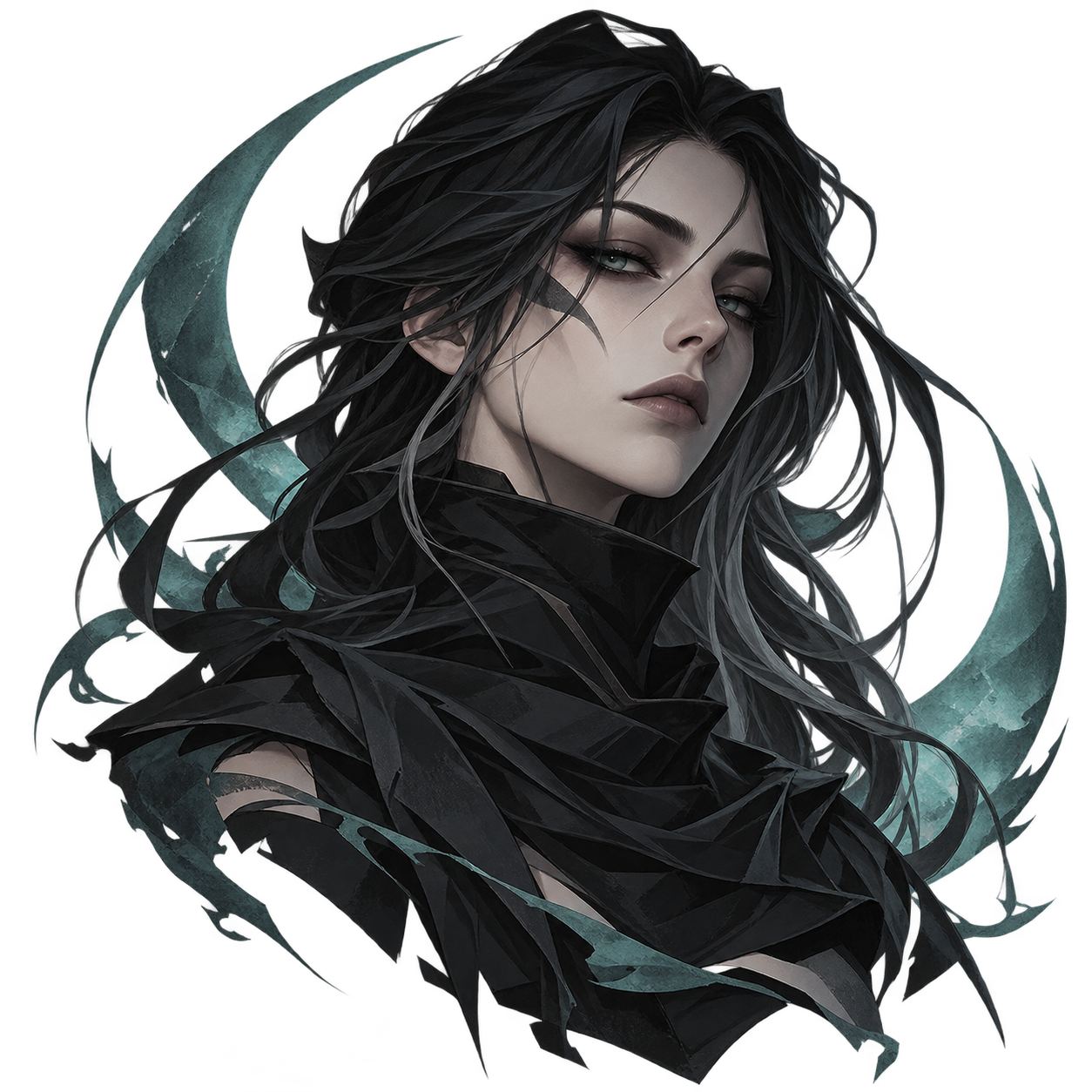}}}\hspace{6pt}}\eeagradienttitle}}
\makeatother
\maketitle
\raggedbottom
\begin{strip}
\centering
\includegraphics[width=0.86\textwidth]{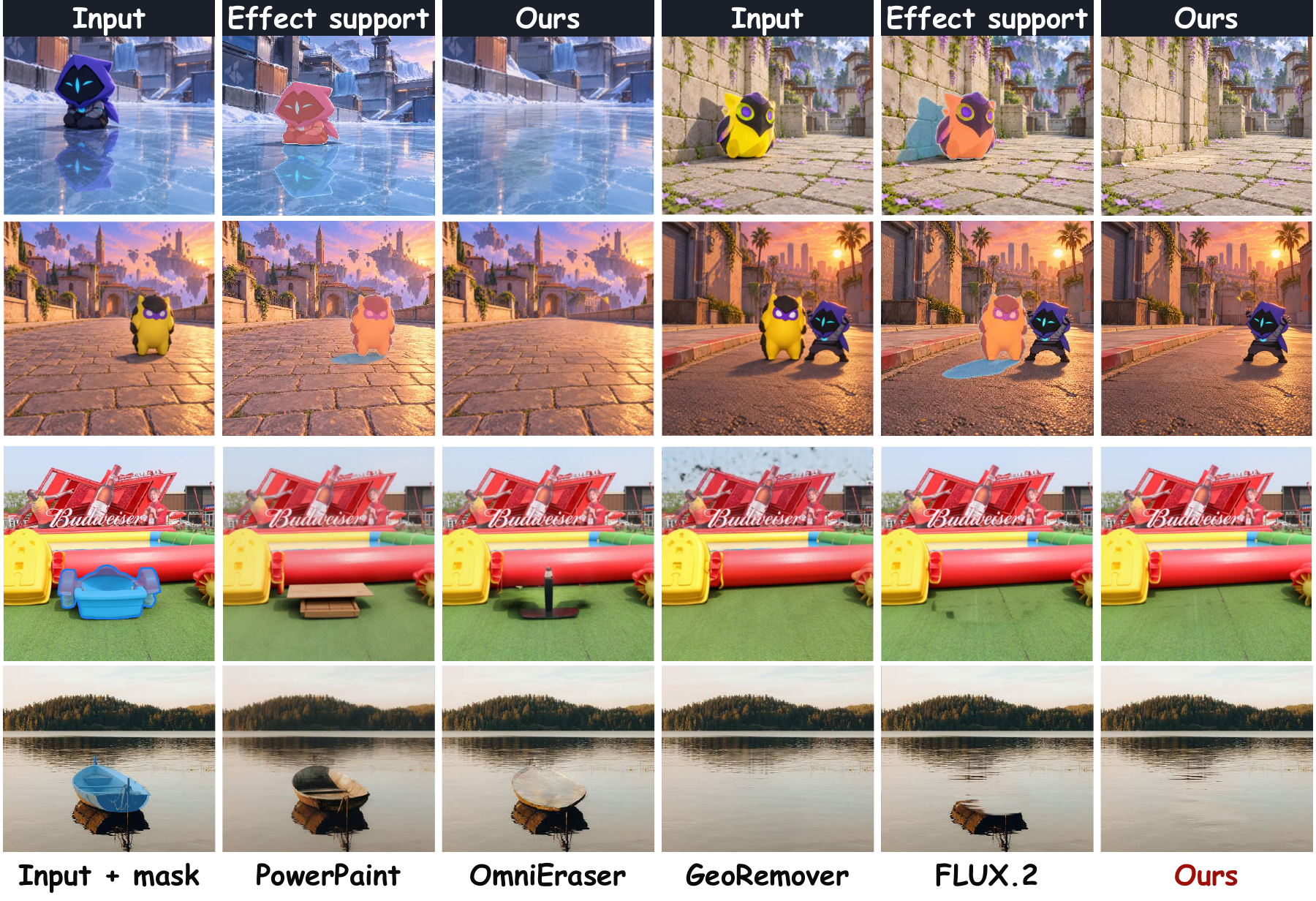}
\captionsetup{hypcap=false}
\captionof{figure}{\textbf{Explicit effect attribution for object removal.}
The upper panels show selected objects (coral), edit support (light blue), and removal results. The support overlays are AI-assisted illustrations, not EEA predictions. The lower panels compare object removal methods, with blue overlays marking the input masks.}
\captionsetup{hypcap=true}
\label{fig:teaser}
\end{strip}

\begin{abstract}
\brokenpenalty=100
Removing an object requires identifying its full visual footprint. Shadows and reflections can extend beyond its silhouette, while unrelated objects and their effects must remain intact. We introduce Explicit Effect Attribution (EEA), which models the selected instance's external effects separately from generative reconstruction. Given an image and an object mask, EEA uses object-conditioned relations over frozen multi-level DINOv3 features to associate scene evidence with the target. Scene-wide affinity complements these relations with distant appearance cues, while spatial refinement adjusts the predicted extent. Effect annotations and paired radiometric changes supervise the resulting external-effect field independently of image synthesis. The field, object mask, and a spatial margin define the editing region for a frozen generator; source compositing preserves content outside this region. On RemovalBench and RORD-Val, EEA with frozen FLUX.2 [klein] achieves PSNR scores of 27.66~dB and 26.24~dB, respectively. Controlled experiments on OBER-Test further show that accurate effect localization improves reconstruction quality while reducing background modification. To test reuse across generators, we transfer the same attribution checkpoint to frozen FLUX.1-Fill and improve reconstruction without retraining.
\par
\noindent Code: \url{https://github.com/xiuwk0820/EEA}.
\par
\end{abstract}

\section{Introduction}
\label{sec:intro}

Removing a selected object requires reconstructing the region it occupied as well as eliminating its effects on the scene. Shadows can extend across distant surfaces, and reflections can appear on materials outside the visible object boundary. ObjectDrop~\cite{winter2024objectdrop} and OmniEraser~\cite{wei2025omnieraser} use paired observations to study removal with such effects; instance-shadow detection~\cite{wang2020instanceshadow,wang2021shadowrelation} studies their association with the objects that cast them. A complete edit must remove the target and its effects while preserving unrelated background and other objects.

Pretrained generative models have substantially improved image reconstruction~\cite{li2022mat,rombach2022ldm}. Object-removal methods build on these priors through task-specific training or generator adaptation, using conditional guidance, attention, and diffusion-pathway design~\cite{jiang2025smarteraser,liu2025erasediffusion,zhu2025georemover,zhao2026objectclear}; others control attention at inference without generator fine-tuning~\cite{sun2025attentiveeraser}. The editable region determines which parts of the scene a generator can reconstruct. An object mask may leave a displaced shadow or reflection behind, while geometric expansion can expose unrelated content to modification. Visual influence is not determined by distance alone: equal-sized regions can provide different removal instructions depending on their placement.

We formulate \emph{instance-conditioned effect attribution} as the prediction of a selected object's external effects from an image and its mask. The resulting effect field makes the spatial decision explicit before synthesis: it can be supervised and evaluated against effect annotations, then combined with the object mask to guide reconstruction. This interface separates \emph{where to edit} from \emph{how to reconstruct}, allowing the same prediction to guide different frozen generators.

We instantiate this idea as \textbf{Explicit Effect Attribution} (EEA). A frozen DINOv3 encoder~\cite{simeoni2025dinov3} extracts multi-level scene features; object-conditioned attention, scene-wide affinity, and geometry-aware refinement predict an external-effect field. Effect annotations and paired radiometric changes train the attribution head, while the visual encoder and generator remain frozen. At inference, thresholding the field and combining it with the object mask defines a support for reconstruction. Source compositing preserves the observed image outside the generation support. The same trained attribution model provides this spatial guidance to FLUX.2 [klein]~\cite{flux22025} and FLUX.1-Fill~\cite{flux2024}, without generator fine-tuning or backend-specific attribution retraining.

We evaluate effect localization and removal on OBER-Test, RemovalBench, and RORD-Val. We test the spatial interface by comparing learned support with geometric expansion under a fixed generator and the same final editable area, including the generation margin. On OBER-Test, learned support raises effect coverage from 0.681 to 0.949 and external-region PSNR from 19.30 to 25.18~dB; stable-background MAE decreases from 0.682 to 0.420, a reduction of about 38\%. On RemovalBench, it improves PSNR by 1.39~dB with FLUX.2 and 4.34~dB with FLUX.1-Fill using the same attribution checkpoint. These controls connect support placement to effect recovery and demonstrate reuse across two frozen generators.

Our contributions are threefold:
\begin{itemize}[leftmargin=1.35em,itemsep=1pt,topsep=2pt,parsep=0pt]
    \item We formulate instance-conditioned effect attribution to predict a selected object's external effects before reconstruction.
    \item We develop an independently supervised spatial interface that links the selected instance to scene-wide evidence and guides frozen generators.
    \item We connect attribution to reconstruction through equal-area support controls and reuse one attribution checkpoint with two frozen generators across three benchmarks.
\end{itemize}

\begin{figure*}[!t]
\centering
\includegraphics[width=\textwidth]{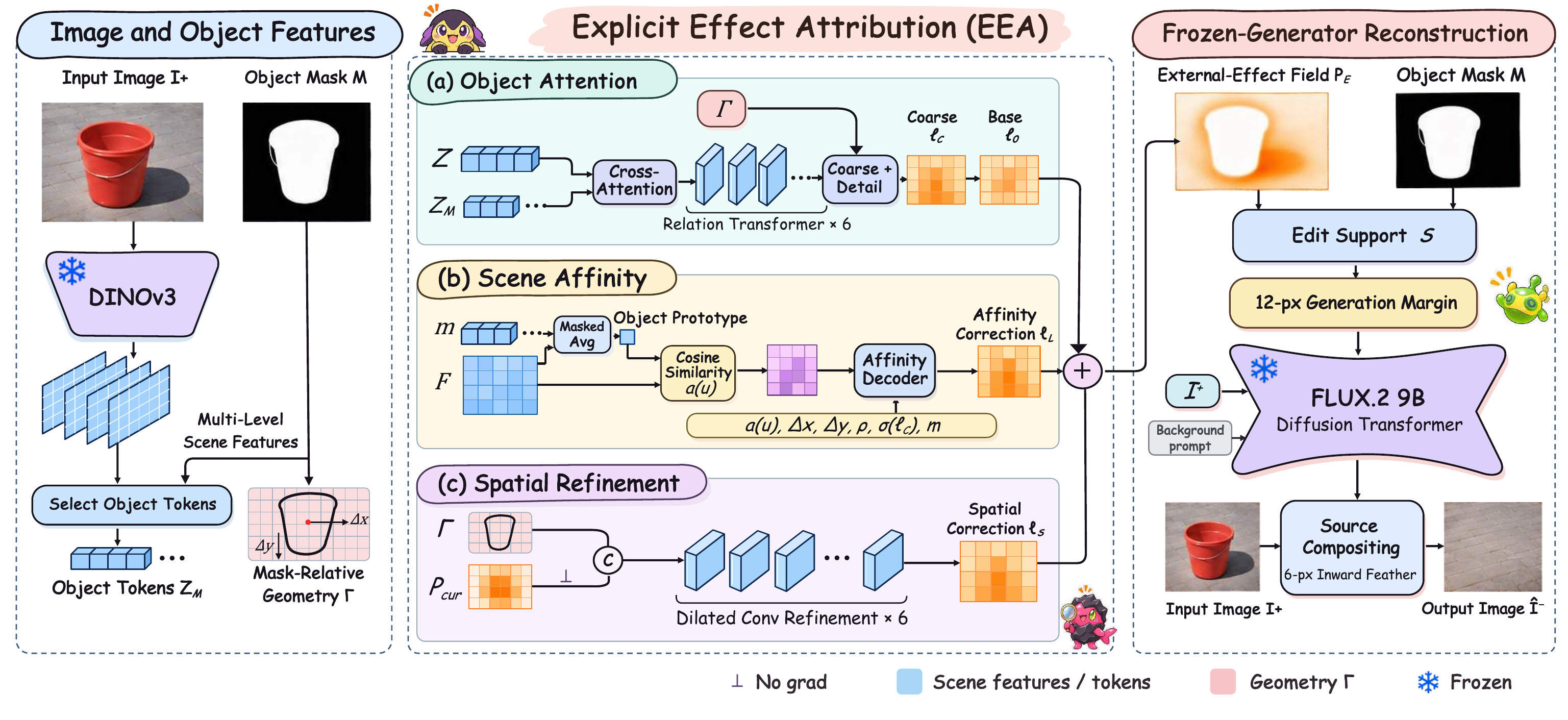}
\caption{\textbf{Explicit Effect Attribution.} Frozen DINOv3 image features and the object mask condition three attribution paths. The predicted external-effect field defines an editable support for frozen-generator reconstruction, followed by source compositing. The current probability is $P_{\mathrm{cur}}=\sigma(\ell_0+\ell_L)$; $\perp$ denotes stop-gradient. Images and intermediate maps are schematic.}
\label{fig:framework}
\end{figure*}

\section{Related Work}

\paragraph{Inpainting and object removal.}
Inpainting uses context encoders~\cite{pathak2016context}, contextual attention~\cite{yu2018context}, and gated convolutions~\cite{hu2019gatedconv}. LaMa~\cite{suvorov2022lama} uses Fourier convolutions, while MAT~\cite{li2022mat} and ZITS++~\cite{cao2023zits} exploit transformer representations. Diffusion inpainting includes latent diffusion~\cite{rombach2022ldm}, BrushNet~\cite{ju2024brushnet}, and TurboFill~\cite{xie2025turbofill}. For object removal, RORem~\cite{li2025rorem} curates paired data with human feedback, SmartEraser~\cite{jiang2025smarteraser} retains the masked region as guidance, and EraDiff~\cite{liu2025erasediffusion} calibrates diffusion pathways. CLIPAway~\cite{ekin2024clipaway} guides removal with focused embeddings, while Attentive Eraser~\cite{sun2025attentiveeraser} redirects self-attention during sampling. Because the object mask describes only the visible target, its effects may lie on other surfaces. EEA predicts an instance-specific spatial instruction for the reconstruction model. 

\paragraph{Object effects and instance association.}
ObjectDrop~\cite{winter2024objectdrop} uses paired observations, while Paint by Inpaint~\cite{wasserman2025paint} learns insertion from removal. OmniEraser~\cite{wei2025omnieraser} learns effect removal from paired video frames; OmniPaint~\cite{yu2025omnipaint} models object removal and insertion with physical effects. GeoRemover~\cite{zhu2025georemover} separates geometry removal from appearance rendering; ObjectClear~\cite{zhao2026objectclear} supervises object--effect attention inside an adapted generator and uses its attention maps for image fusion. TurboClear~\cite{guo2026turboclear} distills object-effect removal into one step. OSOR~\cite{zhou2026osor} adapts a diffusion backbone and adds an alpha head for mask-adaptive compositing. Instance-shadow detection~\cite{wang2020instanceshadow,wang2021shadowrelation} pairs shadows with their casters; MetaShadow~\cite{wang2025metashadow} supports object-centered shadow detection, removal, and synthesis. ShadowFormer~\cite{guo2023shadowformer} studies shadow removal, while Object-WIPER~\cite{kushwaha2026objectwiper} considers object and effect removal in video. EEA learns an instance-conditioned effect field before sampling. The field can be evaluated directly and reused as support for frozen generators; in our experiments, one attribution model supplies both FLUX.2 and FLUX.1-Fill.

\paragraph{Spatial control of generative priors.}
Generation can be conditioned through cross-attention in Prompt-to-Prompt~\cite{hertz2022prompt2prompt}, language instructions in InstructPix2Pix~\cite{brooks2023instructpix2pix}, examples in Paint by Example~\cite{yang2023paintbyexample}, and spatial control in ControlNet~\cite{zhang2023controlnet}. SDEdit~\cite{meng2022sdedit} and DiffEdit~\cite{couairon2023diffedit} guide image or mask-based editing; diffusion posterior sampling~\cite{chung2022dps} and FreeDoM~\cite{yu2023freedom} add sampling-time objectives. These controls specify what to generate or constrain the generation process. EEA instead predicts where the selected object's effects occur before reconstruction. The predicted support is combined with the object mask and passed to a frozen generator.

\section{Methodology}
\label{sec:method}

Figure~\ref{fig:framework} shows EEA, which predicts a selected object's external effects as an independent spatial interface for reconstruction. The attribution network produces an effect field before synthesis; thresholding the field and combining it with the object mask yields an editable region for a frozen generator. We describe the prediction task, supervision, and reconstruction below; full implementation details appear in \suppref{app:method}.

\subsection{Problem Setup}
\label{sec:formulation}

Given an image $I^+\in[0,1]^{H\times W\times3}$ and a binary object mask $M$, we seek an image $\widehat I^-$ with the selected instance and its effects removed. Paired training data provide a clean image $I^-$ and an object--effect annotation $E^\star$. Let $V=1-M$ and $y=VE^\star$ denote the external domain and its binary effect target. The ideal support $S^\star=M\cup y$ must satisfy
\begin{equation}
\widehat I^-|_{S^\star}\approx I^-|_{S^\star},\quad
\widehat I^-|_{\bar S^\star}=I^+|_{\bar S^\star},
\label{eq:support}
\end{equation}
where $|_S$ restricts an image to pixels in $S$ and $\bar S^\star$ is the complement of $S^\star$.
These conditions require both effect recovery and preservation. The object mask identifies the instance, while $y$ specifies its influence beyond the silhouette. EEA learns the conditional effect field $p_E(u\mid I^+,M)$ from these annotations. Its support can be disconnected: spatial proximity alone does not determine ownership. Inference requires only $I^+$ and $M$.

\begin{figure}[t]
\centering
\includegraphics[width=\columnwidth]{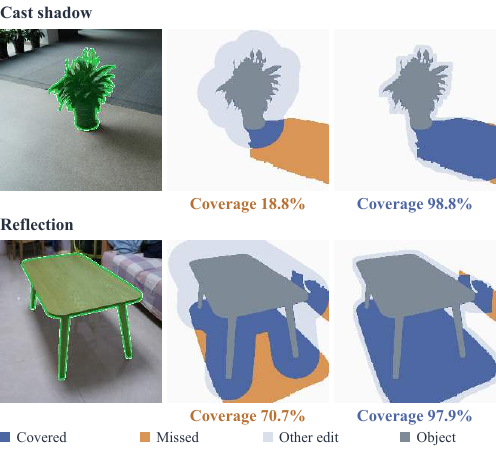}
\caption{Equal-area support diagnostics. The input, geometric expansion, and EEA support are shown with the same final editable area, including the synthesis margin. Colors indicate covered effects, missed effects, edits outside the annotated effects, and object pixels excluded from effect evaluation. Matched crops contain the selected object, the full annotated effect, and both complete edit supports. Coverage is computed on the full image.}
\label{fig:spatial-representations}
\end{figure}

\subsection{Instance-Conditioned Effect Attribution}
\label{sec:attribution-network}

\paragraph{Conditioning on instance identity.}
Effect attribution depends on which object is selected, even when the scene is unchanged. Frozen multi-level DINOv3 features~\cite{simeoni2025dinov3} provide scene tokens $Z$ after learned projection and averaging. Pooling $M$ onto this grid selects object tokens $Z_M$. Cross-attention relates every scene location to this selected instance; a relation transformer then propagates the conditioned evidence:
\begin{equation}
\widetilde Z=\operatorname{Rel}\!\left(
Z+\operatorname{MHA}(Z,K_M,K_M)+P\right),
\label{eq:objectrelation}
\end{equation}
where $K_M=[Z_M;0]$ includes a null key and $P$ encodes position. This exchange conditions attribution on the target while allowing distant locations to interact. Geometry $\Gamma(u)=[I^+(u),M(u),u-c_M,\|u-c_M\|_2]$, with normalized coordinates $u$ relative to centroid $c_M$, supplies local appearance and displacement. A decoder combines $\widetilde Z$ and $\Gamma$ into coarse logits $\ell_c$ and a higher-resolution base field $\ell_0$. Changing $M$ changes the object keys and geometry while preserving the frozen scene features, enabling the same network to query different targets in one image.

\begin{table*}[!t]
\centering
\maintablestyle
\setlength{\tabcolsep}{1.3pt}
\setlength{\aboverulesep}{1.5pt}
\setlength{\belowrulesep}{1.5pt}
\setlength{\cmidrulesep}{0pt}
\sisetup{
  mode=text,
  detect-weight=true,
  table-number-alignment=center,
  table-column-width=0.067\textwidth
}

\caption{
Quantitative comparison on RemovalBench and RORD-Val.
Methods are categorized by reconstruction approach; EEA trains an attribution head while freezing both generators. Best and second-best tabulated values are shown in \textbf{bold} and \underline{underlined}.
}
\label{tab:main}

\begin{tabular*}{\textwidth}{@{\extracolsep{\fill}}
ll|
>{\raggedleft\rightskip=7pt\arraybackslash}p{0.067\textwidth}
>{\raggedleft\rightskip=7pt\arraybackslash}p{0.067\textwidth}
>{\raggedleft\rightskip=7pt\arraybackslash}p{0.067\textwidth}
>{\raggedleft\rightskip=7pt\arraybackslash}p{0.067\textwidth}
>{\raggedleft\rightskip=11pt\arraybackslash}p{0.067\textwidth}
|>{\raggedleft\rightskip=7pt\arraybackslash}p{0.067\textwidth}
>{\raggedleft\rightskip=7pt\arraybackslash}p{0.067\textwidth}
>{\raggedleft\rightskip=7pt\arraybackslash}p{0.067\textwidth}
>{\raggedleft\rightskip=7pt\arraybackslash}p{0.067\textwidth}
>{\raggedleft\rightskip=11pt\arraybackslash}p{0.067\textwidth}
}
\toprule

\multirow{2}{*}{\textbf{Method}} & \multirow{2}{*}{\textbf{Approach}} &
\multicolumn{5}{c|}{\textbf{RemovalBench}} &
\multicolumn{5}{c}{\textbf{RORD-Val}} \\
\noalign{\global\aboverulesep=0pt \global\belowrulesep=0pt}
\cmidrule(lr){3-7}\cmidrule(lr){8-12}
\noalign{\vskip-\cmidrulewidth}
\noalign{\global\aboverulesep=1.5pt \global\belowrulesep=1.5pt}

&
& \multicolumn{1}{c}{\makebox[0pt][c]{\hspace*{-4pt}\raisebox{-1.2pt}[0pt][0pt]{\textbf{FID}$\downarrow$}}}
& \multicolumn{1}{c}{\raisebox{-1.2pt}[0pt][0pt]{\textbf{CMMD}$\downarrow$}}
& \multicolumn{1}{c}{\raisebox{-1.2pt}[0pt][0pt]{\textbf{LPIPS}$\downarrow$}}
& \multicolumn{1}{c}{\raisebox{-1.2pt}[0pt][0pt]{\textbf{PSNR}$\uparrow$}}
& \multicolumn{1}{c|}{\makebox[0pt][c]{\hspace*{-4pt}\raisebox{-1.2pt}[0pt][0pt]{\textbf{AS}$\uparrow$}}}

& \multicolumn{1}{c}{\makebox[0pt][c]{\hspace*{-4pt}\raisebox{-1.2pt}[0pt][0pt]{\textbf{FID}$\downarrow$}}}
& \multicolumn{1}{c}{\raisebox{-1.2pt}[0pt][0pt]{\textbf{CMMD}$\downarrow$}}
& \multicolumn{1}{c}{\raisebox{-1.2pt}[0pt][0pt]{\textbf{LPIPS}$\downarrow$}}
& \multicolumn{1}{c}{\raisebox{-1.2pt}[0pt][0pt]{\textbf{PSNR}$\uparrow$}}
& \multicolumn{1}{c}{\makebox[0pt][c]{\hspace*{-4pt}\raisebox{-1.2pt}[0pt][0pt]{\textbf{AS}$\uparrow$}}}
 \\

\midrule

ZITS++~\cite{cao2023zits}
 & {Inpainting} & 108.38 & 0.374 & 0.158 & 19.62 & 4.56 & 107.44 & 0.448 & 0.274 & 21.17 & 4.12 \\

MAT~\cite{li2022mat}
 & {Inpainting} & 123.78 & 0.366 & 0.164 & 17.88 & 4.51 & 136.53 & 0.455 & 0.281 & 19.18 & 4.38 \\

LaMa~\cite{suvorov2022lama}
 & {Inpainting} & 99.88 & 0.351 & 0.156 & 18.72 & 4.55 & 100.21 & 0.294 & 0.229 & 20.50 & 4.23 \\

LDM~\cite{rombach2022ldm}
 & {Inpainting} & 108.79 & 0.365 & 0.157 & 19.24 & 4.47 & 128.19 & 0.506 & 0.221 & 19.02 & 4.12 \\

SD-Inpaint~\cite{rombach2022ldm}
 & {Inpainting} & 119.60 & 0.419 & 0.274 & 17.02 & 4.48 & 143.69 & 0.494 & 0.308 & 16.83 & 4.61 \\

SDXL-Inpaint~\cite{podell2023sdxl}
 & {Inpainting} & 104.97 & 0.398 & 0.187 & 17.87 & 4.63 & 147.01 & 0.460 & 0.210 & 17.69 & 4.76 \\

FLUX.1-Fill~\cite{flux2024}
 & {Inpainting} & 176.29 & 0.499 & 0.102 & 20.57 & 4.52 & 80.50 & 0.205 & 0.085 & 21.28 & \textbf{5.24} \\

PowerPaint~\cite{zhuang2024powerpaint}
 & {Gen. adaptation} & 114.55 & 0.392 & 0.240 & 18.25 & 4.56 & 102.33 & 0.408 & 0.241 & 18.29 & 4.38 \\

OmniEraser~\cite{wei2025omnieraser}
 & {Gen. adaptation} & \underline{39.52} & 0.208 & 0.133 & 21.11 & 4.66 & 43.71 & 0.153 & 0.166 & 22.13 & 4.99 \\

GeoRemover~\cite{zhu2025georemover}
 & {Gen. adaptation} & \textbf{29.88} & 0.089 & 0.124 & 25.52 & 4.54 & 31.15 & 0.182 & 0.103 & 23.70 & 4.69 \\

ObjectClear~\cite{zhao2026objectclear}
 & {Gen. adaptation} & 48.93 & \underline{0.033} & 0.175 & \underline{25.81} & \underline{4.82} & \textbf{26.66} & 0.149 & \underline{0.076} & \underline{25.25} & 4.80 \\

RePaint~\cite{lugmayr2022repaint}
 & {Sampling control} & 102.65 & 0.741 & 0.378 & 19.86 & 4.38 & 114.64 & 2.345 & 0.525 & 17.68 & 4.71 \\

BLD~\cite{avrahami2023blendedlatent}
 & {Sampling control} & 128.66 & 0.553 & 0.233 & 17.43 & 4.39 & 224.61 & 0.862 & 0.273 & 17.13 & 4.74 \\

CLIPAway~\cite{ekin2024clipaway}
 & {Sampling control} & 108.40 & 0.272 & 0.254 & 18.78 & 4.48 & 81.28 & 0.545 & 0.278 & 16.36 & 4.19 \\

Attentive Eraser~\cite{sun2025attentiveeraser}
 & {Sampling control} & 55.49 & 0.232 & 0.146 & 20.60 & 4.50 & 96.77 & 0.233 & 0.221 & 20.24 & 4.77 \\

BrushNet~\cite{ju2024brushnet}
 & {Aux. branch} & 120.97 & 0.549 & 0.191 & 18.68 & 4.63 & 234.87 & 0.745 & 0.293 & 16.51 & 4.41 \\

\midrule

\textbf{EEA (FLUX.2)}
 & {Attribution head} & 50.55 & \textbf{0.029} & \textbf{0.078} & \textbf{27.66} & \textbf{4.91} & \underline{30.91} & \textbf{0.034} & \textbf{0.056} & \textbf{26.24} & 5.02 \\

\textbf{EEA (FLUX.1-Fill)}
 & {Attribution head} & 84.53 & 0.203 & \underline{0.093} & 25.36 & 4.57 & 53.83 & \underline{0.078} & 0.084 & 22.83 & \underline{5.06} \\

\bottomrule
\end{tabular*}
\end{table*}

\begin{figure*}[t]
  \centering
  \includegraphics[width=\textwidth]{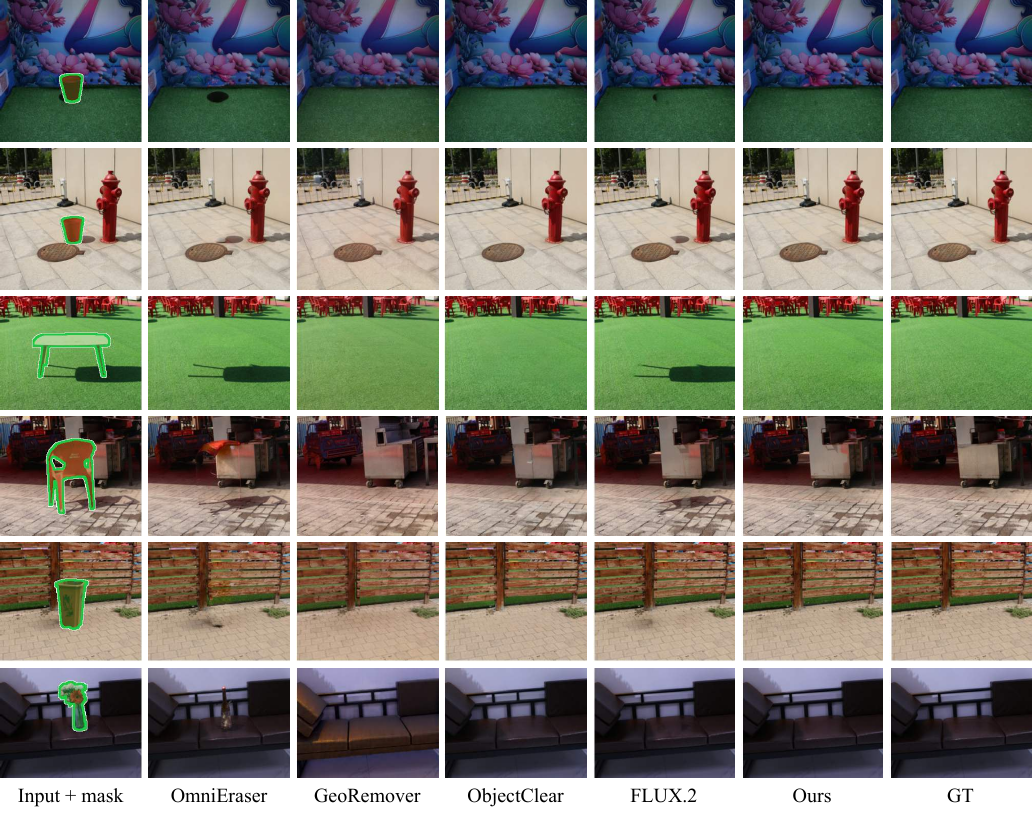}
  \caption{Selected OBER-Test examples comparing object-removal methods. Green outlines mark the supplied object masks; each row uses the same target across methods.}
  \label{fig:qualitative}
\end{figure*}

\paragraph{Associating distant appearances.}
Shadows and reflections can change appearance across surfaces and separate from the object. We complement contextual relations with a scene-wide affinity between normalized deep features $F$ and an object prototype $\bar f_M$. The prototype is $\bar f_M=\operatorname{Norm}\!\left(\frac{\sum_u m(u)F(u)}{\max(1,\sum_u m(u))}\right)$, where $m$ is the pooled mask:
\begin{equation}
a(u)=F(u)^\top\bar f_M.
\label{eq:scene-affinity}
\end{equation}
The affinity decoder combines $a$, mask-relative geometry, the pooled mask, and coarse probabilities to predict an additive correction $\ell_L$. Conditioning similarity on the current spatial estimate uses appearance as evidence without treating resemblance as effect ownership. The full-image affinity imposes no connectivity or maximum-distance constraint.

\paragraph{Refining spatial extent.}
The global association must be refined into boundaries on observed surfaces. A convolutional refinement path uses geometry and the current probability $P_{\mathrm{cur}}=\sigma(\ell_0+\ell_L)$ to predict a correction $\ell_S$, stopping gradients through the probability input. The final external-effect field is
\begin{equation}
p_E=V\odot\sigma(\ell_0+\ell_L+\ell_S).
\label{eq:effect-field}
\end{equation} Dilated convolutions connect local boundaries with extended effect structure. Additive logit corrections allow affinity and refinement to increase or suppress the base attribution; multiplying by $V$ confines prediction to the external domain.

\subsection{Learning Effect Attribution}
\label{sec:attribution-learning}

Effect annotations specify membership, while paired observations provide the signed appearance change at each affected pixel. We train the attribution network using both signals:
\begin{equation}
\mathcal L_{\rm attr}=\mathcal L_{\rm effect}
+\lambda_{\rm rad}\mathcal L_{\rm rad}.
\label{eq:attribution-loss}
\end{equation}
With $\ell=\ell_0+\ell_L+\ell_S$, spatial supervision is
\begin{equation}
\mathcal L_{\rm effect}=\mathcal B(\ell)+\lambda_c\mathcal B(\ell_c)+\mathcal L_{\rm far}.
\label{eq:spatial-objective}
\end{equation}
Here $\mathcal B$ combines balanced classification, overlap, and hard negatives. Supervision at the final and coarse scales teaches the network ownership at both resolutions; $\mathcal L_{\rm far}$ reweights positives by mask-relative distance $\rho$ to emphasize underrepresented distant effects.

An auxiliary residual head shares the base decoder representation and predicts $r_\phi$ toward $r^\star=\operatorname{clip}(I^--I^+)$. The radiometric objective combines effect reconstruction with background regularization:
\begin{equation}
\mathcal L_{\rm rad}=\mathcal L_{\rm rgb}+\lambda_{\rm bg}\mathcal L_{\rm bg}.
\label{eq:radiometric-objective}
\end{equation}
The first term applies smooth-$L_1$ to residual predictions on annotated effects; the second penalizes residual magnitude on unaffected external pixels. The residual and spatial heads share the base representation, so paired appearance errors also supervise features used to localize effects. Membership labels specify which changes belong to the selected instance. Only the effect field is used at inference. We use $\lambda_c=0.3$, $\lambda_{\rm rad}=0.15$, and $\lambda_{\rm bg}=2/15$; the residual target is clipped to $[-0.5,0.5]$. The visual encoder and generator remain frozen throughout attribution training.

\subsection{Support-Driven Reconstruction}
\label{sec:reconstruction}

\noindent\textbf{Editable region.}
On the generation grid, we combine the thresholded effect field with the object mask and add a synthesis margin:
\begin{equation}
S=M\cup\mathbf1[p_E>\tau],\qquad S_g=\mathcal D_\delta(S).
\label{eq:thresholdsupport}
\end{equation}

\noindent\textbf{Reconstruction and preservation.}
A frozen generator produces $G=\mathcal G_\psi(I^+,S_g;q)$ under a fixed background-continuation prompt $q$. We retain the original observation through compositing:
\begin{equation}
\widehat I^-=\alpha\odot G+(1-\alpha)\odot I^+,
\label{eq:source-composite}
\end{equation}
where $\alpha$ feathers the support's inner boundary and is zero outside $S_g$. Let $e_G=G-I^-$ and $e_{\rm src}=I^+-I^-$ denote the generator error and the input discrepancy. Subtracting the clean reference yields
\begin{equation}
\widehat I^--I^-=\alpha\odot e_G+(1-\alpha)\odot e_{\rm src}.
\label{eq:reconstruction-error}
\end{equation}
The error therefore combines generated-region error with retained input discrepancy. An effect omitted outside $S_g$ persists, while an unnecessary edit exposes observed content to synthesis.

\noindent\textbf{Equal-area allocation.}
For $A=S_g$, let $N_{\rm miss}$ count annotated effect pixels outside $A$, and $N_{\rm extra}$ count edited external pixels outside the annotation. Since $A$ contains $M$,
\begin{equation}
N_{\rm extra}-N_{\rm miss}=|A|-|M|-|y|.
\label{eq:area-budget}
\end{equation}
At fixed final area, each additional covered effect pixel replaces an extra edit pixel. This motivates the controls in Fig.~\ref{fig:spatial-representations}. The same attribution checkpoint guides frozen FLUX.2 [klein]~\cite{flux22025} and FLUX.1-Fill~\cite{flux2024}; reconstruction is evaluated separately under each backend.

\section{Experiments}
\label{sec:experiments}

Additional implementation details and results appear in \suppref{app:evaluation}.

\subsection{Experimental Protocol}

\paragraph{Dataset and tasks.}
We train the attribution head on paired OBER data~\cite{zhao2026objectclear} to associate selected objects with external effects. Each example contains an object-present image, an aligned clean plate, an object mask, and effect annotations.

We evaluate removal on RemovalBench and RORD-Val, and both effect localization and removal on OBER-Test. Inference requires only the input image and object mask. Clean plates and effect annotations provide reconstruction and localization references, respectively.

\paragraph{Baselines.}
We compare five categories of baselines by reconstruction mechanism. \emph{Convolutional and transformer inpainting} includes LaMa, ZITS++, and MAT; \emph{generative inpainting} includes RePaint, BLD, LDM, SD-Inpaint, SDXL-Inpaint, and FLUX.1-Fill; \emph{mask-conditioned editing} includes PowerPaint and BrushNet; \emph{object-and-effect removal} includes OmniEraser, GeoRemover, and ObjectClear; and \emph{inference-time removal guidance} includes CLIPAway and Attentive Eraser.

To examine the role of predicted support, we compare the object mask, geometric expansion, and EEA support with sampling settings fixed within each generator. Geometric expansion matches EEA in final editable area.

\paragraph{Evaluation metrics.}
Following OmniEraser and GeoRemover~\cite{wei2025omnieraser,zhu2025georemover}, we report FID~\cite{heusel2017fid}, CMMD~\cite{jayasumana2024cmmd}, LPIPS~\cite{zhang2018lpips}, PSNR, and Aesthetic Score (AS). FID and CMMD measure distributional differences between generated and reference image sets; CMMD uses CLIP features~\cite{radford2021clip}. LPIPS measures paired perceptual differences, PSNR measures pixel-level reconstruction quality, and AS evaluates aesthetic quality. Lower FID, CMMD, and LPIPS and higher PSNR and AS are better. LPIPS for our outputs uses SqueezeNet; evaluation protocols vary across methods.

We evaluate external-effect localization using IoU, recall, external-pixel AP, and far AP, measuring region overlap, effect recovery, prediction ranking, and distant-effect localization. Far AP evaluates pixels farther than 0.15 image diagonals from the nearest object pixel. All localization metrics exclude the object mask. Effect coverage measures the fraction of annotated external-effect pixels reached by the final edit support.

For regional reconstruction analysis on RemovalBench, we define external changes and stable background from the input--reference difference. On the 0--255 RGB scale, maximum-channel differences of at least 12 identify external changes, while differences below 3 identify stable background; both exclude a three-pixel object margin. External PSNR measures reconstruction against the clean plate, and background MAE measures output change from the input on stable background. Evaluation regions are shared across support choices.

\begin{table}[!t]
\begingroup
\centering
\maintablestyle
\captionof{table}{Three-branch attribution ablation on held-out OBER development scenes. Each reduced head is retrained. Metrics evaluate external effects outside $M$ at threshold 0.50.}
\label{tab:effect-localization}
\setlength{\tabcolsep}{2pt}
\begin{tabular*}{\columnwidth}{@{\extracolsep{\fill}}ccccc@{}}
\toprule
\multicolumn{3}{c}{\textbf{Attribution components}} & \multicolumn{2}{c}{\textbf{Localization}} \\
\cmidrule(lr){1-3}\cmidrule(lr){4-5}
Object Attn. & Affinity & Refinement & IoU$\uparrow$ & Rec.$\uparrow$ \\
\midrule
-- & $\checkmark$ & $\checkmark$ & 0.783 & 0.914 \\
$\checkmark$ & -- & $\checkmark$ & 0.792 & 0.911 \\
$\checkmark$ & $\checkmark$ & -- & 0.795 & 0.915 \\
\midrule
$\checkmark$ & $\checkmark$ & $\checkmark$ & \textbf{0.813} & \textbf{0.947} \\
\bottomrule
\end{tabular*}
\endgroup
\par\vspace{10pt}
\begingroup
\centering
\maintablestyle
\captionof{table}{Frozen-generator support controls on RemovalBench. The same EEA field supplies both generators. $D_{\rm final}(M)$ matches $S_g$ in final editable area. Ext. PSNR evaluates fixed paired-change regions.}
\label{tab:ablation}
\setlength{\tabcolsep}{2.5pt}
\begin{tabular}{@{}>{\raggedright\arraybackslash}p{\dimexpr0.40\columnwidth-2.5pt\relax}*{2}{>{\centering\arraybackslash}p{\dimexpr0.18\columnwidth-5pt\relax}}>{\centering\arraybackslash}p{\dimexpr0.24\columnwidth-2.5pt\relax}@{}}
\toprule
\noalign{\vskip-\belowrulesep}
\rowcolor{black!6}[0pt][0pt]
\multicolumn{4}{@{}p{\columnwidth}@{}}{\textbf{(a) FLUX.2 [klein] 9B}} \\
\addlinespace[2pt]
\textbf{Support} & PSNR$\uparrow$ & LPIPS$\downarrow$ & Ext. PSNR$\uparrow$ \\
\midrule
Object mask $M$ & 25.67 & 0.079 & 16.43 \\
$D_{\rm final}(M)$ & 26.27 & 0.081 & 17.48 \\
Predicted $S$ & \textbf{27.66} & \textbf{0.078} & \textbf{20.04} \\
\midrule
\noalign{\vskip-\belowrulesep}
\rowcolor{black!6}[0pt][0pt]
\multicolumn{4}{@{}p{\columnwidth}@{}}{\textbf{(b) FLUX.1-Fill}} \\
\addlinespace[2pt]
\textbf{Support} & PSNR$\uparrow$ & LPIPS$\downarrow$ & Ext. PSNR$\uparrow$ \\
\midrule
Object mask $M$ & 20.57 & 0.102 & 15.41 \\
$D_{\rm final}(M)$ & 21.02 & 0.112 & 15.65 \\
Predicted $S$ & \textbf{25.36} & \textbf{0.093} & \textbf{18.57} \\
\bottomrule
\end{tabular}
\endgroup
\end{table}

\subsection{Implementation Details}

The attribution head uses frozen DINOv3 layers $\{8,16,24,32\}$, a width-384, depth-6 relation transformer, and spatial refinement with dilation rates $1,2,4,8,16,32$. External-effect annotations and paired RGB residuals supervise training. Validation localization performance selects the checkpoint.

At inference, we threshold the effect field at 0.50, union it with the object mask, and add a 12-pixel margin. FLUX.2 [klein] 9B uses 14 steps with a fixed background-continuation prompt, a maximum image side of 768, and six-pixel inward feathering for source compositing.

Attribution runs once before generation; the generator, text encoder, VAE, and visual backbone remain frozen. Synchronized warm inference at $768\times768$ on one H100 80GB GPU takes 3.52~s on average, with 35.40~GiB peak allocated memory. Sampling and decoding account for 87\% of runtime.

\setcounter{topnumber}{1}

\begin{figure}[t]
\begingroup
\centering
\includegraphics[width=\columnwidth]{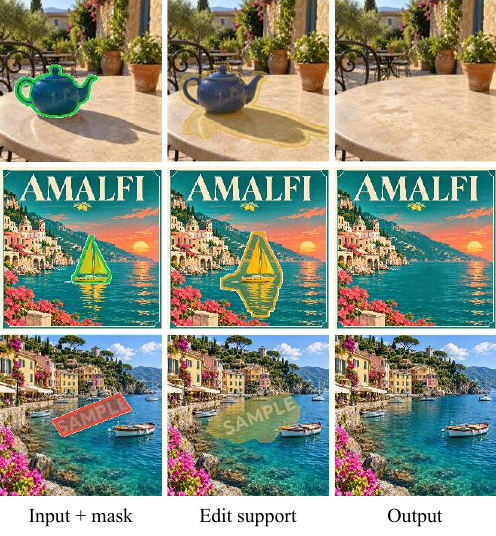}
\captionof{figure}{Qualitative editing with a fixed EEA checkpoint and a frozen generator. Rows show cast-shadow removal, illustrated boat/reflection removal, and synthetic watermark removal. Green and red mark input masks; yellow marks edit support. For the illustrated boat in the second row, object-connected support uses a 24-pixel margin on a $1024\times1024$ grid. All examples use the background-continuation prompt.}
\label{fig:generalization}
\endgroup
\end{figure}

\begin{figure}[t]
\begingroup
\centering
\includegraphics[width=\columnwidth]{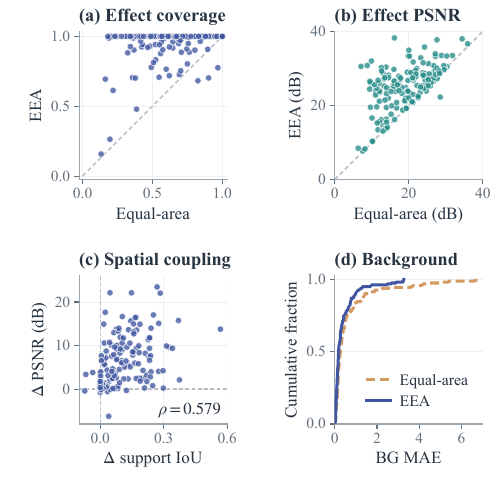}
\captionof{figure}{Equal-area analysis on 163 OBER-Test images. (a,b) Per-image effect coverage and effect-region PSNR; dashed lines indicate equality. (c) Gains in support IoU and effect PSNR. (d) Distribution of stable-background MAE (0--255 RGB scale).}
\label{fig:mechanistic-analysis}
\endgroup

\end{figure}

\subsection{Main Results}

Table~\ref{tab:main} compares EEA with image inpainting and object removal methods on RemovalBench and RORD-Val. With frozen FLUX.2, EEA achieves CMMD 0.029, LPIPS 0.078, and PSNR 27.66~dB on RemovalBench, and 0.034, 0.056, and 26.24~dB, respectively, on RORD-Val, ranking first among the listed methods in CMMD, LPIPS, and PSNR on both benchmarks. Compared with ObjectClear, EEA improves PSNR by 1.85~dB and 0.99~dB on the two benchmarks, with lower LPIPS. Distributional metrics favor different methods: GeoRemover obtains lower RemovalBench FID, while ObjectClear obtains the lowest RORD-Val FID.

To evaluate reuse across generators, we pass the effect field from one attribution checkpoint to frozen FLUX.2 and FLUX.1-Fill through their native mask interfaces, without generator fine-tuning or attribution retraining. On RemovalBench, replacing the object-mask support with EEA support raises FLUX.2 full-image PSNR from 25.67 to 27.66~dB and external PSNR from 16.43 to 20.04~dB. For FLUX.1-Fill, the corresponding scores rise from 20.57 to 25.36~dB and from 15.41 to 18.57~dB. The same effect field thus improves object-and-effect removal across frozen generators.

\subsection{Qualitative Analysis}
\label{sec:qualitative-analysis}

Figure~\ref{fig:qualitative} compares removal results. In row 3, OmniEraser and native FLUX.2 remove the table from the lawn but retain its shadow extending to the right, leaving a visible trace of the target.

GeoRemover and ObjectClear remove objects and their effects in these examples, but some outputs also alter surrounding content. In row 6, GeoRemover removes the flowers but turns part of the dark sofa brown. In row 2, ObjectClear removes the bucket and its nearby effect but also erases the protruding detail on the adjacent manhole cover, changing a non-target structure. EEA removes the table and its shadow, preserves the manhole-cover detail, and retains the sofa's original color after removing the flowers. These cases demonstrate object-and-effect removal with surrounding details preserved.

\subsection{Ablation Study}
\label{sec:ablation}

We conduct attribution-component and effect-aware support ablations to evaluate component contributions to localization and support contributions to reconstruction across generators.

\paragraph{Attribution components.}
We remove object attention, scene affinity, and spatial refinement individually and retrain each reduced head to assess their contributions to localization accuracy and effect recall. In Table~\ref{tab:effect-localization}, the complete head achieves 0.813 external-effect IoU and 0.947 recall on held-out OBER development scenes, outperforming all reduced variants. The three branches therefore jointly improve effect localization. Additional capacity-matched convolutional-head comparisons are reported in \suppref{app:matched-heads}.

\paragraph{Effect-aware support.}
We compare geometric expansion and EEA support with equal final editable area under frozen FLUX.1-Fill and FLUX.2, keeping sampling settings fixed within each backend. On RemovalBench, EEA raises FLUX.1-Fill PSNR from 21.02 to 25.36~dB, a gain of 4.34~dB, and FLUX.2 PSNR from 26.27 to 27.66~dB, a gain of 1.39~dB. LPIPS and external PSNR also improve for both backends in Table~\ref{tab:ablation}. EEA thus improves reconstruction at the same editing budget and provides effective spatial guidance across frozen generators.

\subsection{Effect Localization and Reconstruction Quality}
\label{sec:localization-reconstruction}

To examine the relationship between effect localization and reconstruction, we compare geometric expansion and EEA support on OBER-Test with the generator and final editable area fixed.

In Fig.~\ref{fig:mechanistic-analysis}(a,b), EEA raises effect coverage from 0.681 to 0.949 and external PSNR from 19.30 to 25.18~dB. Panel (c) shows a positive correlation between gains in support IoU and external PSNR, with $\rho=0.579$, linking improved localization to improved reconstruction. Panel (d) shows stable-background MAE decreasing from 0.682 to 0.420. On these scenes, EEA improves effect removal while reducing background modification.

\subsection{Qualitative Transfer}
\label{sec:generalization}

We fix the attribution checkpoint and background-continuation prompt to examine visual transfer. Figure~\ref{fig:generalization} shows the input mask, predicted edit support, and output for a cast shadow, an illustrated boat and reflection, and a synthetic watermark.

In row 1, the teapot casts a shadow extending to the right across the table. EEA covers both the teapot and its shadow, and the output continues the table's color and texture. In row 2, support extends from the illustrated sailboat to its reflection. Removal preserves the coastal buildings, sunset, and surrounding water in the original illustration style. In row 3, EEA localizes the synthetic watermark in a landscape photograph; reconstruction preserves the nearby boat, coastal buildings, and water appearance. These examples illustrate how the same spatial predictor guides edits across different visual styles and targets.

\section{Conclusion}

Explicit Effect Attribution predicts a selected object's external effects as a spatial interface before image reconstruction. On OBER-Test, equal-area controls with a frozen generator show improved effect recovery and reduced background modification. The same attribution checkpoint improves RemovalBench PSNR by 1.39~dB with FLUX.2 and 4.34~dB with FLUX.1-Fill, demonstrating reuse across two frozen generators. The effect field also makes attribution measurable before synthesis.

\clearpage
\section*{LLM Usage Statement}
OpenAI ChatGPT, including Codex, assisted with experimental code and grammatical editing of this paper. The object-removal experiments use the pretrained FLUX.2 [klein] and FLUX.1-Fill generative models, as described in the paper. The authors take responsibility for the content, evidence, citations, and final manuscript.

{
    \small
    \bibliographystyle{ieeenat_fullname}
    \bibliography{paper_references}
}

\clearpage
\appendix
\raggedbottom
\makeatletter
\setlength{\@fptop}{0pt}
\setlength{\@dblfptop}{0pt}
\setlength{\@dblfpsep}{9pt}
\setlength{\@dblfpbot}{0pt plus 1fil}
\renewcommand\paragraph{\@startsection{paragraph}{4}{\z@}%
  {0.7ex plus 0.2ex minus 0.1ex}{-0.65em}%
  {\normalfont\normalsize\bfseries}}
\makeatother
\setcounter{dbltopnumber}{3}
\renewcommand{\dbltopfraction}{0.98}
\renewcommand{\dblfloatpagefraction}{0.75}
\setlength{\dblfloatsep}{9pt}
\setlength{\dbltextfloatsep}{10pt}
\setlength{\abovedisplayskip}{5pt plus 1pt minus 1pt}
\setlength{\belowdisplayskip}{5pt plus 1pt minus 1pt}
\setlength{\abovedisplayshortskip}{3pt plus 1pt}
\setlength{\belowdisplayshortskip}{4pt plus 1pt minus 1pt}
\setcounter{page}{1}
\renewcommand{\thepage}{S\arabic{page}}
\twocolumn[{
\centering
{\Large\bfseries \thetitle\par}
\vspace{0.5em}
{\Large Supplementary Material\par}
\vspace{1em}
}]
\setlength{\floatsep}{12pt plus 2pt minus 2pt}
\setlength{\textfloatsep}{13pt plus 2pt minus 2pt}
\setlength{\intextsep}{10pt plus 2pt minus 2pt}
\setlength{\dblfloatsep}{12pt plus 2pt minus 2pt}
\setlength{\dbltextfloatsep}{13pt plus 2pt minus 2pt}
\renewcommand{\arraystretch}{1.15}
\clubpenalty=10000
\widowpenalty=10000
\displaywidowpenalty=10000
\AddToHook{cmd/subsection/before}{\Needspace{4\baselineskip}}
\AddToHook{cmd/section/before}{\Needspace{7\baselineskip}}

\setcounter{figure}{0}
\renewcommand{\thefigure}{S\arabic{figure}}
\renewcommand{\theHfigure}{supp.\arabic{figure}}
\setcounter{table}{0}
\renewcommand{\thetable}{S\arabic{table}}
\renewcommand{\theHtable}{supp.\arabic{table}}
\setcounter{equation}{0}
\renewcommand{\theequation}{S\arabic{equation}}
\renewcommand{\theHequation}{supp.\arabic{equation}}

\setlength{\abovedisplayskip}{7pt plus 1pt minus 1pt}
\setlength{\belowdisplayskip}{7pt plus 1pt minus 1pt}
\setlength{\abovedisplayshortskip}{4pt plus 1pt}
\setlength{\belowdisplayshortskip}{5pt plus 1pt minus 1pt}

\section{Methodological Details}
\label{app:analysis}
\label{app:method}

Following Sec.~\mainref{sec:method}, we detail the instance-conditioned representation, the localization and radiometric objectives, and the interface to frozen reconstruction. Architectural sizes and numerical loss weights instantiate the operators and grouped objectives in the main text. The attribution network predicts the effect field before generation; its parameters are learned independently of the reconstruction model.

\subsection{Object-conditioned Support Estimation}

\paragraph{Multi-level visual representation.}
The frozen DINOv3 ViT-H+ encoder maps the resized $592\times592$ observation to four $37\times37$ patch grids with 1,280 channels. We use hidden states at layers $\{8,16,24,32\}$, discard the class and register tokens, and apply trainable projections to a common width.
The four projected grids are averaged and flattened to obtain $Z\in\mathbb R^{N\times384}$, where $N=37^2$.
Adaptive maximum pooling maps $M$ to the patch grid. The selected patches form object keys $Z_M$; a zero-valued null key keeps attention defined for an empty mask. Flattened scene tokens attend to these keys before a six-layer relation transformer processes the full scene:
\begin{equation}
 \widetilde Z=\operatorname{Rel}_6\!\left(
 Z+\operatorname{MHA}(Z,K_M,K_M)+P\right) .
\label{eq:app-object-attention}
\end{equation}
Here $K_M=[Z_M;0]$ includes the null key, and $P$ is a learned spatial embedding. The operator $\operatorname{Rel}$ in Eq.~\mainref{eq:objectrelation} denotes this six-layer transformer. Both attention modules use eight heads and width 384. The object-conditioned exchange supplies instance-specific evidence, while the relation transformer propagates it between spatially separated locations.

\paragraph{Geometry and scene affinity.}
For normalized image coordinates $(x,y)\in[-1,1]^2$, we compute mask-relative geometry.
The centroid $c_M$ is the mean normalized coordinate of the masked pixels, using a denominator of at least one for empty masks. The offsets are $(\Delta x,\Delta y)=u-c_M$, and the radial distance is $\rho=\|u-c_M\|_2$.
The seven-channel representation $\Gamma=[I^+,M,\Delta x,\Delta y,\rho]$ enters the convolutional geometry path. Its low-resolution features combine with $\widetilde Z$ to predict coarse logits. A separate detail stem and decoder refine this estimate on a $259\times259$ grid.

For long-range association, let $F(u)$ be a channel-normalized feature from the deepest DINOv3 grid and let $m$ be the pooled object mask. We construct
\begin{equation}
 \bar f_M=\operatorname{Norm}\!\left(\frac{\sum_u m(u)F(u)}{\max(1,\sum_um(u))}\right) .
\label{eq:app-scene-affinity}
\end{equation}
The similarity is $a(u)=F(u)^\top\bar f_M$. A scene-relation decoder receives the six channels $[a,\Delta x,\Delta y,\rho,\sigma(\ell_c),m]$ and produces an additive logit correction $\ell_L$. This path combines object appearance, displacement, and coarse effect evidence over the complete image.

\paragraph{Spatial refinement and deployment support.}
The spatial refinement path takes the seven-channel geometry representation and the current effect probability. Six convolutional blocks use dilation rates $1,2,4,8,16,32$, providing spatial context at several ranges. With $\ell_0$ denoting the coarse-plus-detail logits,
\begin{equation}
\begin{aligned}
 \ell_S&=R_S\!\left[\Gamma,\operatorname{sg}\{\sigma(\ell_0+\ell_L)\}\right],\\
 p_E&=(1-M)\odot\sigma(\ell_0+\ell_L+\ell_S).
\end{aligned}
\label{eq:app-refinement}
\end{equation}
Here $\Gamma$ is the geometry representation and $\operatorname{sg}$ stops gradients through the probability supplied to the refinement path. All logits are interpolated to a shared grid before addition. The refinement head starts with zero output, so its initial prediction equals the preceding estimate. Deployment resizes $p_E$ to the image grid and constructs $S=M\cup\{p_E>0.50\}$, followed by the common margin $\delta=12$ pixels; the threshold in Eq.~\mainref{eq:thresholdsupport} is $\tau=0.50$. The field can represent disconnected effects because no connectivity constraint is imposed on $S$.

For any external pixel $u$ (where $V(u)=1$), the additive decomposition also has a multiplicative interpretation in odds:
\begin{equation}
\frac{p_E(u)}{1-p_E(u)}=e^{\ell_0(u)}e^{\ell_L(u)}e^{\ell_S(u)}.
\label{eq:app-odds}
\end{equation}
Thus, each learned correction can raise or lower the base odds without requiring a connected support; this identity follows directly from the sigmoid.

\subsection{Supervision of Support Attribution}

\paragraph{Balanced support loss.}
Let $t$ be the resized effect annotation, $V=1-M$ the valid mask, and $y=Vt$ the external-effect target. Resizing is performed at the resolution of the corresponding logits. For nonnegative weights $W$, write $\langle f\rangle_W=\sum_uW(u)f(u)/\max(1,\sum_uW(u))$. With pointwise binary cross-entropy $b(\ell,y)$, the spatial term $\mathcal B(\ell)$ in Eq.~\mainref{eq:spatial-objective} is defined below, with $t$ and $V$ implicit:
\begin{equation}
\begin{aligned}
 \mathcal B(\ell)&=\langle b(\ell,t)\rangle_{Vt}+0.7\langle b(\ell,t)\rangle_{V(1-t)}\\
 &\quad+\mathcal L_{\rm Dice}+0.2\mathcal L_{\rm hard}.
\end{aligned}
\label{eq:app-balanced-loss}
\end{equation}
The hard-negative term averages the largest 5\% of negative-pixel BCE values within each image. The per-image Dice term uses probabilities $p=V\sigma(\ell)$.
For a batch of $B$ images, its exact form is
\begin{equation}
\mathcal L_{\rm Dice}=1-\frac{1}{B}\sum_{i=1}^{B}
\frac{2\sum_u p_i(u)t_i(u)+1}{\sum_u p_i(u)+\sum_u t_i(u)+1}.
\label{eq:app-dice}
\end{equation}
Separating positive and negative means prevents the larger background region from dominating the sparse effect label. The Dice term measures overlap, while hard-negative mining emphasizes confusing background locations.

\paragraph{Distant effects and radiometric supervision.}
The radial distance $\rho$ defines $V_{\rm far}=Vy\,\mathbf1[\rho>0.45]$ and $W_{\rm far}=Vy(1+3\mathbf1[\rho>0.45])$. Additional supervision emphasizes distant positive pixels using centroid distance. Far AP instead uses distance to the nearest object pixel, so the training and evaluation regions differ.
The distant-effect objective is
\begin{equation}
\mathcal L_{\rm far}=0.8\langle b(\ell,y)\rangle_{W_{\rm far}}
+0.4\langle\operatorname{softplus}(-\ell)\rangle_{V_{\rm far}}.
\label{eq:app-far}
\end{equation}
These terms increase the contribution of distant positive pixels, including the weak end of an elongated cast shadow. A three-channel auxiliary head predicts a bounded residual $r_\phi=0.5\tanh(h_\phi)$, supervised by the resized pair difference $r^\star=\operatorname{clip}(I^--I^+,-0.5,0.5)$ for images normalized to $[0,1]$. Writing $\ell=\ell_0+\ell_L+\ell_S$, the complete attribution objective is
\begin{equation}
\mathcal L_{\rm attr}=\mathcal L_{\rm effect}+0.15\mathcal L_{\rm rad}.
\label{eq:app-localizer-objective}
\end{equation}
The appearance-residual loss on annotated effects is
\begin{equation}
\mathcal L_{\rm rgb}=\left\langle\operatorname{SL1}_{0.05}(r_\phi-r^\star)\right\rangle_t.
\end{equation}
RGB channels are averaged before spatial aggregation. The background regularizer is
\begin{equation}
\mathcal L_{\rm bg}=\left\langle\|r_\phi\|_1/3\right\rangle_{\max(V-t,0)}.
\end{equation}
The smooth-$L_1$ penalty is $\operatorname{SL1}_{\beta}(e)=e^2/(2\beta)$ for $|e|<\beta$ and $|e|-\beta/2$ otherwise, with $\beta=0.05$. The residual head supplies supervision during training; inference uses the effect field. In the notation of Eqs.~\mainref{eq:attribution-loss}--\mainref{eq:radiometric-objective}, $\mathcal L_{\rm effect}=\mathcal B(\ell)+0.3\mathcal B(\ell_c)+\mathcal L_{\rm far}$ and $\mathcal L_{\rm rad}=\mathcal L_{\rm rgb}+\frac{2}{15}\mathcal L_{\rm bg}$, with $\lambda_c=0.3$, $\lambda_{\rm bg}=2/15$, and $\lambda_{\rm rad}=0.15$. Substituting these definitions recovers Eq.~\ref{eq:app-localizer-objective}.

\subsection{Support Construction and Reconstruction}

\paragraph{Inference support.}
The supplied object and thresholded external field define $S$. We construct $S_g$ using a $25\times25$ maximum filter, equivalent to a 12-pixel square margin on the generation grid. Masks use nearest-neighbor resizing and probabilities use bilinear resizing. The field is predicted once; the generator receives the observed RGB image, the binary generation support, and the shared background-continuation prompt. FLUX.2 [klein] 9B, its text encoder, and VAE remain frozen and use a configured 14-step inpainting schedule.

\paragraph{Image-space preservation.}
After decoding, the generated image and support are resized to the original input grid. An inward distance transform defines $\alpha$: it is zero outside $S_g$, increases linearly over six boundary pixels, and equals one in the interior. Equation~\mainref{eq:source-composite} blends the generated region with the original image. Subtracting the clean reference gives the decomposition in Eq.~\mainref{eq:reconstruction-error}:
\begin{equation}
\widehat I^- - I^-=\alpha\odot(G-I^-)+(1-\alpha)\odot(I^+-I^-).
\label{eq:app-reconstruction-error}
\end{equation}
At any pixel outside $S_g$, $\alpha=0$, so the output equals the input and its discrepancy from the clean reference is $I^+-I^-$. Inside the feathered boundary both terms contribute; in the fully generated interior only the first remains. The margin supplies space for boundary synthesis, and the inward feather keeps the observed exterior unchanged. The saved support therefore records which pixels can be reconstructed.

\paragraph{Equal-area accounting.}
For the binary support $A=S_g$, the counts in the main text are $N_{\rm miss}=\sum_u y(u)(1-A(u))$ and $N_{\rm extra}=\sum_u V(u)(1-y(u))A(u)$. Write $T=\sum_u y(u)A(u)$ for covered annotated effects. Since $y$ excludes $M$ and $A$ contains $M$, the annotation and editable area partition as
\begin{equation}
|y|=T+N_{\rm miss},\quad |A|=|M|+T+N_{\rm extra}.
\label{eq:app-partition}
\end{equation}
Subtracting these identities gives Eq.~\mainref{eq:area-budget}. For two supports $A_1,A_2$ with equal final area and the same input mask and effect annotation, this further implies
\begin{equation}
N_{\rm extra}(A_1)-N_{\rm extra}(A_2)
=N_{\rm miss}(A_1)-N_{\rm miss}(A_2).
\label{eq:app-equal-area}
\end{equation}
Consequently, a reduction in missed annotated pixels corresponds exactly to a reduction in edits outside the annotation under this area constraint. The identity concerns support allocation on the shared generation grid; paired reconstruction and stable-background metrics separately evaluate its image-space consequences.

\setlength{\abovedisplayskip}{5pt plus 1pt minus 1pt}
\setlength{\belowdisplayskip}{5pt plus 1pt minus 1pt}
\setlength{\abovedisplayshortskip}{3pt plus 1pt}
\setlength{\belowdisplayshortskip}{4pt plus 1pt minus 1pt}
\section{Training Data and Exploratory Analysis}
\label{app:data}

\subsection{Data Representation and Injection}

Each OBER record stores input, clean plate, object mask, object-effect mask, subset, and split. The loader decodes the image pair as RGB, binarizes masks, and constructs effect supervision as $y=E^\star\odot(1-M)$. $I^+$ and $M$ condition the localizer; the clean plate supervises the auxiliary radiometric residual during training; and the removal generator receives only the observed image, selected support, and shared prompt at inference.

Crop siblings are grouped by (subset, base-pair ID) before a deterministic hash assigns development folds. This keeps crops from the same source pair in a single fold. OBER-Test, OBER-Wild, and RORD-Val are excluded from training and model selection. Distributed workers shard the remaining stream by rank and worker, then use deterministic row-group and row shuffling.

\subsection{Dataset Composition}

\begin{figure}[t]
\centering
\includegraphics[width=\columnwidth]{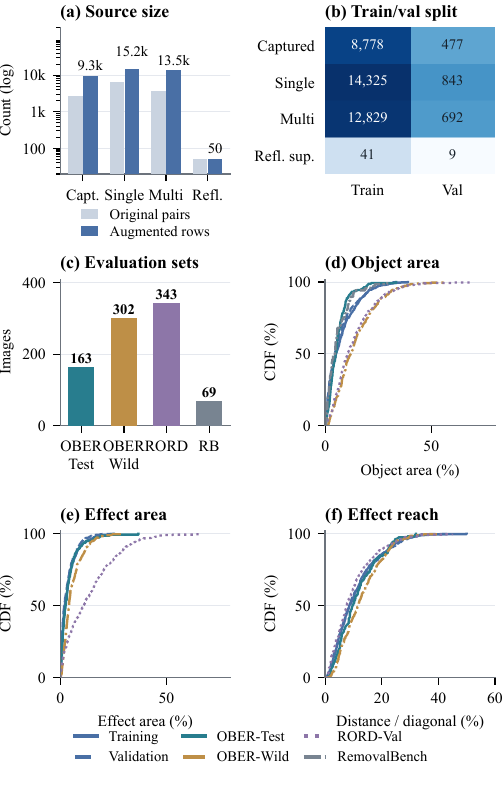}
\caption{Dataset composition and spatial statistics. (a,b) Source sizes and group-wise development split; Single/Multi are simulated shadows and Refl. suppl. is the reflection supplement. (c) Evaluation sizes (RB: RemovalBench). (d,e) Object and external-effect areas as image percentages. (f) The 95th-percentile effect-to-object distance, normalized by image diagonal. Effect statistics use nonempty OBER annotations; RemovalBench contributes to (c,d).}
\label{fig:app-data-eda}
\end{figure}

The audited archive contains 53 training Parquet shards with 37,994 augmented rows and approximately 27~GB of data. One held-out archive shard contains 808 rows from OBER-Test, OBER-Wild, and RORD-Val. Attribution and annotated reconstruction results use the named OBER-Test subset; archive-wide statistics are identified separately. Figure~\ref{fig:app-data-eda} summarizes source counts, the fixed development split, held-out evaluation sets, and the spatial distribution of objects and their external effects.

OBER combines camera-captured pairs with simulated shadow compositions and a model-assisted reflection supplement~\cite{zhao2026objectclear}. The captured data already include indoor mirror reflections. The additional reflection pairs are curated from real-world reflection inputs using model-assisted clean targets. The archive key \texttt{synthetic\_reflection} names this reflection supplement. Figure~\ref{fig:app-data-eda} summarizes the construction streams and spatial extent of their effect annotations.

Captured observations and augmented compositions jointly expose the model to changes in lighting, surfaces, object placement, and instance interactions. Figure~\mainref{fig:generalization} illustrates the fixed predictor on synthesized examples from several visual domains. Group-wise splitting keeps source-pair crops in one partition. Spatial statistics use 512 sampled rows per development split, the complete held-out shard, and nearest-neighbor mask resizing to $256\times256$. Object statistics use the supplied benchmark masks; effect statistics use OBER annotations. RemovalBench contributes object-mask statistics only.

\section{Evaluation Protocol and Implementation Details}
\label{app:training}
\label{app:evaluation}

\subsection{Inputs, Prompt, and Shared Settings}

Each example provides an observed image $I^+$ and object mask $M$. The localizer predicts an external-effect map, thresholds it at $0.50$, and unions it with $M$ to form support $S$. \par\smallskip
\noindent\textbf{Shared reconstruction prompt.}\par\nobreak\smallskip
\begingroup
\small\itshape\raggedright
\hyphenpenalty=10000\exhyphenpenalty=10000
\leftskip=0.8em\rightskip=0.8em
\noindent Seamlessly continue the surrounding background surfaces, colors, textures, straight edges, and existing lighting through the masked region. Empty scene with no foreground object. Photorealistic.\par
\endgroup
\smallskip

\noindent This prompt is fixed across all EEA benchmark images, support controls, and removal ablations. ObjectClear uses its official prompt, ``remove the instance of object''.

\begin{table}[!htb]
\centering
\caption{Primary model identities, software versions, and inference settings.}
\label{tab:app-implementation}
\begingroup
\maintablestyle
\setlength{\tabcolsep}{3pt}
\setlength{\aboverulesep}{0pt}
\setlength{\belowrulesep}{0pt}
\setlength{\extrarowheight}{1pt}
\renewcommand{\arraystretch}{1.12}
\begin{tabular}{@{}>{\raggedright\arraybackslash}p{0.34\columnwidth}>{\raggedright\arraybackslash}p{\dimexpr0.66\columnwidth-6pt\relax}@{}}
\toprule
\rowcolor{cvprhead}\textbf{Component} & \textbf{Model or configuration} \\
\midrule
Effect localizer & DINOv3 ViT-H+; layers 8, 16, 24, 32 \\
Generator & FLUX.2 [klein] 9B \\
\midrule
\rowcolor{cvprhead}\textbf{Software} & \textbf{Version} \\
\midrule
Python & 3.10.16 \\
PyTorch & 2.9.1+cu128 \\
Transformers & 4.56.2 for attribution; 5.18.0 for generation \\
Diffusers & 0.40.0 \\
\midrule
\rowcolor{cvprhead}\textbf{Inference} & \textbf{Setting} \\
\midrule
Resolution & Maximum side 768; external-effect field $259\times259$ \\
Support & Threshold 0.50; dilation 12 pixels \\
Sampling & 14 flow steps \\
Compositing & Inward feather 6 pixels \\
\bottomrule
\end{tabular}
\endgroup
\end{table}

Removal uses the checkpoint selected at update 1,500 of the 1,600-update refinement stage by development IoU across candidate thresholds, with the inference threshold fixed to 0.50. Within each backend, removal controls share this checkpoint and the frozen generator. A $25\times25$ maximum filter adds the 12-pixel margin to predicted support. The final-area control selects pixels closest to $M$ until its generation mask has exactly the same editable-pixel count as $S_g$. It matches the edit budget on the final generation grid.

\subsection{Software Versions and Feature Consistency}
\label{app:software}

The effect localizer uses Transformers 4.56.2, matching its training environment. Both FLUX backends use Transformers 5.18.0. We run localization and synthesis in separate processes and pass the saved effect-probability field between them.

DINOv3 inference retains the attribution training environment, keeping the encoder features consistent with the trained head. Saved probability fields provide the interface to both generator runtimes. All reported EEA results use this configuration.

\subsection{Metrics and Aggregation}
\label{app:metrics}

\paragraph{Notation.}
For $N$ paired examples, let $P_i$ be a generated image, $G_i$ its aligned clean plate, and $\Omega_i$ the image grid. RGB values lie in $[0,255]$. Full-image reconstruction metrics align predictions to the clean-plate resolution. A larger IoU, precision, recall, PSNR, or AS is better; a smaller FID, CMMD, or LPIPS is better.

\paragraph{Effect localization.}
Localization measures external effects outside the supplied object mask. Let $A_i$ contain pixels outside $M_i$ with $p_{E,i}>0.50$, and let $B_i$ contain annotated effect pixels outside $M_i$. Summing true positives, false positives, and false negatives across the evaluation set gives
\begin{equation}
\begin{aligned}
\mathrm{IoU}&=\frac{\mathrm{TP}}{\max(1,\mathrm{TP}+\mathrm{FP}+\mathrm{FN})},\\
\mathrm{Precision}&=\frac{\mathrm{TP}}{\max(1,\mathrm{TP}+\mathrm{FP})},\\
\mathrm{Recall}&=\frac{\mathrm{TP}}{\max(1,\mathrm{TP}+\mathrm{FN})}.
\end{aligned}
\label{eq:app-localization-metrics}
\end{equation}
True positives count predicted pixels in $B_i$; false positives count predicted pixels outside $B_i$; false negatives count reference pixels missed by $A_i$. Counts are summed over images. IoU measures overall localization overlap, precision measures the fraction of predictions assigned correctly, and recall measures effect recovery. Object pixels are excluded.

\paragraph{FID.}
We extract 2,048-dimensional Inception-v3 pool3 features with the \texttt{pytorch-fid} backbone~\cite{heusel2017fid}. Let $(\mu_P,\Sigma_P)$ and $(\mu_G,\Sigma_G)$ be the empirical means and sample covariances of generated and clean features. Then
\begin{equation}
\begin{aligned}
\mathrm{FID}&=\|\mu_P-\mu_G\|_2^2+\operatorname{tr}(\Sigma_P+\Sigma_G)\\
&\quad-2\operatorname{tr}\!\left[(\Sigma_P^{1/2}\Sigma_G\Sigma_P^{1/2})^{1/2}\right].
\end{aligned}
\label{eq:app-fid}
\end{equation}
This compares distributions over complete image sets. To evaluate the covariance term for a small benchmark, we center and scale the row-feature matrices as $U$ and $V$ by $\sqrt{N-1}$. The cross trace in Eq.~\ref{eq:app-fid} equals $\|UV^\top\|_*$, the sum of singular values. The implementation evaluates this equivalent expression in float64, including when the empirical covariances are singular. Table~\mainref{tab:main} also includes previously reported baseline values. Following OmniEraser~\cite{wei2025omnieraser}, we evaluate 69 RemovalBench pairs from the publicly available Hugging Face release and 343 RORD-Val pairs.

\paragraph{CMMD.}
CLIP maximum mean discrepancy~\cite{jayasumana2024cmmd} compares normalized CLIP~\cite{radford2021clip} ViT-L/14@336 image embeddings $z_i=\phi(P_i)/\|\phi(P_i)\|_2$ and $w_i=\phi(G_i)/\|\phi(G_i)\|_2$. Our implementation uses
\begin{equation}
\begin{aligned}
\mathrm{CMMD}&=\frac{10^3}{N^2}\sum_{i,j=1}^{N}\Big[k(z_i,z_j)\\
&\qquad+k(w_i,w_j)-2k(z_i,w_j)\Big],
\end{aligned}
\label{eq:app-cmmd}
\end{equation}
where $k(a,b)=\exp[-\|a-b\|_2^2/(2\sigma^2)]$ and $\sigma=10$. The within-set sums include their diagonal terms. CMMD compares the feature distributions of complete image sets.

\paragraph{LPIPS.}
For each aligned pair, learned perceptual image patch similarity~\cite{zhang2018lpips} uses the pretrained SqueezeNet feature hierarchy. With channel-normalized features $\widehat f_\ell$ and learned channel calibration weights $a_\ell$,
\begin{equation}
\begin{aligned}
 \delta_{i\ell uv}&=\widehat f_\ell(P_i)_{uv}-\widehat f_\ell(G_i)_{uv},\\
 D_i&=\sum_\ell\frac{1}{H_\ell W_\ell}\sum_{u,v,c}a_{\ell c}\,\delta_{i\ell uv,c}^{2}.
\end{aligned}
\label{eq:app-lpips}
\end{equation}
Here $c$ indexes feature channels, and $H_\ell,W_\ell$ are the spatial dimensions at layer $\ell$. Inputs are mapped to $[-1,1]$, and the reported LPIPS is $N^{-1}\sum_iD_i$. It measures paired perceptual reconstruction, including differences in texture and structure.

\paragraph{PSNR.}
For a nonempty pixel set $R\subseteq\Omega_i$, define
\begin{equation}
\begin{aligned}
\mathrm{MSE}_i(R)&=\frac{1}{3|R|}\sum_{u\in R}\|P_i(u)-G_i(u)\|_2^2,\\
\mathrm{PSNR}_i(R)&=10\log_{10}\frac{255^2}{\mathrm{MSE}_i(R)}.
\end{aligned}
\label{eq:app-psnr}
\end{equation}
Full-image PSNR averages $\mathrm{PSNR}_i(\Omega_i)$ across images, so it is the mean of per-image dB scores.

\paragraph{Regional reconstruction and preservation.}
Evaluation regions are fixed from each input--clean pair and shared by all support choices. Define $d_i(u)=\max_c|I_i^+(u,c)-G_i(u,c)|$ in 8-bit RGB units. With $\mathcal D_3(M_i)$ denoting a three-pixel square margin, the RemovalBench support controls in Table~\mainref{tab:ablation} use
\begin{equation}
\begin{aligned}
 R_i^{\rm ext}&=\{u:d_i(u)\geq12,\ u\notin\mathcal D_3(M_i)\},\\
 R_i^{\rm bg}&=\{u:d_i(u)<3,\ u\notin\mathcal D_3(M_i)\}.
\end{aligned}
\label{eq:app-regions}
\end{equation}
External PSNR compares the output with the clean plate on $R_i^{\rm ext}$; background MAE compares the output with the input on $R_i^{\rm bg}$. Both average image-level measurements. On OBER-Test, external PSNR uses official effect annotations outside the object mask; the stable-background definition remains fixed as above.

\paragraph{AS.}
The LAION aesthetic predictor applies a fixed linear head to the normalized CLIP image embedding:
\begin{equation}
\mathrm{AS}=\frac{1}{N}\sum_{i=1}^N\big(a^\top z_i+b\big).
\label{eq:app-as}
\end{equation}
AS scores the generated images alone. It measures predicted aesthetic quality, whereas paired metrics measure agreement with the clean plate.

\paragraph{Aggregation.}
FID and CMMD use the full output set for each benchmark configuration. Paired LPIPS and PSNR average image-level scores.
For the paired analysis in Table~\mainref{tab:ablation}, each output is matched by image identity to the area-matched control. Win rates count images with better PSNR or LPIPS under learned support. The PSNR interval uses 5,000 bootstrap resamples of image identities and the percentile endpoints of the mean paired difference.

\subsection{Removal Ablation Definitions}

Support controls retain the same prompt, schedule, and source compositing. The object-mask control sets $S=M$ before the common generation margin. The geometric control $D_{\rm final}(M)$ is constructed directly on the generation grid to match the final editable area of predicted support. These support-placement controls use the native frozen generator with the same sampling settings and source compositing.

\subsection{Efficiency and Reproducibility}
\label{app:compute}

Table~\ref{tab:app-efficiency} reports warm EEA inference on one NVIDIA H100 80GB GPU at batch size one, using 14 flow steps. Attribution and generation run in their training-compatible software environments on the same GPU. Synchronized wall-clock timing includes preprocessing, effect prediction, probability-map handoff, support construction, sampling, decoding, and source restoration. Checkpoint loading, input-file reads, output-file writes, and metric computation are excluded. Each resolution uses two warm-up calls followed by repeated measurements on fixed inputs.

\begin{table}[!htb]
\centering\footnotesize
\caption{Warm EEA inference on a single H100 GPU. Mean and p95 are wall-clock latency; peak memory is the aggregate allocated GPU tensor memory of both resident workers.}
\label{tab:app-efficiency}
\setlength{\tabcolsep}{3pt}
\begin{tabular*}{\columnwidth}{@{\extracolsep{\fill}}lrrr@{}}
\toprule
Input & Mean (s) & p95 (s) & Peak (GiB) \\
\midrule
512$\times$512 & 1.65 & 1.68 & 34.65 \\
768$\times$768 & 3.52 & 3.55 & 35.40 \\
\bottomrule
\end{tabular*}
\end{table}

At $768\times768$, effect prediction takes 0.042~s on average, support construction 0.398~s, native sampling and decoding 3.061~s, and source restoration 0.019~s. Sampling accounts for approximately 87\% of the total. Attribution runs once per image and supplies a fixed support throughout reconstruction. Each run record retains input identities, the attribution checkpoint, prompt, resolution, runtime versions, and output provenance. Table~\ref{tab:app-implementation} specifies the deployed configuration.

\paragraph{Deployment efficiency.}
Frozen reconstruction dominates the measured latency. Faster sampling backends therefore offer the largest opportunity to reduce total runtime; a smaller visual encoder or distilled attribution head could additionally reduce attribution cost and memory. Such configurations should be compared jointly for latency, peak memory, effect localization, and removal quality.

\subsection{Training Configuration}
\label{app:training-cost}

The attribution head contains 18,424,551 trainable parameters over 840,592,640 frozen DINOv3 parameters. Training operates on $518\times518$ paired crops with synchronized horizontal flips and 10\% null-object examples. The preceding attribution stage trains the head for 1,200 updates with AdamW (peak learning rate $10^{-4}$, weight decay 0.01), micro-batch one, and four-step gradient accumulation. The learning rate uses a 100-update warm-up and cosine decay. Every 100 updates, we evaluate 64 development samples and select the checkpoint with the highest IoU across validation thresholds; the selected checkpoint is update 1,200. The final refinement stage initializes the relation and affinity paths from their pretrained attribution checkpoint and the new refinement output to zero. It uses AdamW with peak learning rate $5\times10^{-5}$, weight decay 0.01, micro-batch one, four-step gradient accumulation, bfloat16 autocasting, and gradient clipping at norm 1. A 100-update warm-up and cosine schedule set the learning rate over 1,600 refinement updates, following the preceding attribution training. Removal uses the selected update-1,500 checkpoint; 542~s measures this refinement segment including validation. FLUX.2 is absent from attribution optimization.

\RemoveFromHook{cmd/subsection/before}[*]
\RemoveFromHook{cmd/section/before}[*]
\section{Supplementary Experimental Results}
\label{app:ablation-visuals}

This section presents generator transfer, attribution-head controls, complete benchmark results, paired diagnostics, and qualitative evidence.

\subsection{Frozen-Generator Transfer and Support Controls}
\label{app:transfer-protocol}

\paragraph{Shared spatial instruction.}
Both backends reuse the deployed attribution checkpoint and the same saved probability field. The 0.50 threshold, object union, 12-pixel generation margin, maximum side of 768, fixed background-continuation prompt, and six-pixel inward feather remain unchanged. The object-mask control receives the common margin. Equal-area expansion selects pixels by distance from the object until its final generation mask has exactly the same editable-pixel count as learned support. We verify the saved edit masks across backends for every RemovalBench image. No attribution retraining or appearance-guidance module is used in this comparison.

\paragraph{Backend settings.}
FLUX.2 [klein] 9B uses its 14-step native inpainting schedule. FLUX.1-Fill uses 50 steps and native text guidance scale 30. Its inputs are padded along the bottom and right to multiples of 16 and cropped back after decoding; padding leaves the evaluation coordinates unchanged. All three support controls share each backend's sampling settings and random seed 22. Thus, Table~\mainref{tab:ablation} isolates support choice within each generator, while Table~\mainref{tab:main} reports complete EEA outputs under each backend's native configuration. The FLUX.1-Fill baseline in Table~\mainref{tab:main} uses the object-mask control with the common margin and source compositing described here; its RemovalBench outputs are the same as in Table~\mainref{tab:ablation}.

\begin{figure}[!t]
\centering
\includegraphics[width=\columnwidth]{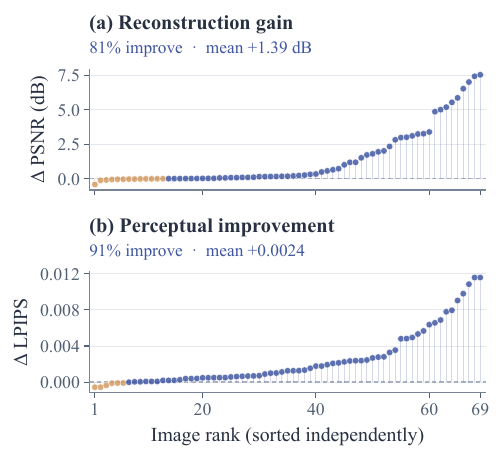}
\caption{Paired RemovalBench gains over equal-area expansion under frozen FLUX.2. Each panel ranks all 69 images independently. Positive values favor EEA: PSNR gain is EEA minus equal-area; LPIPS improvement reverses the subtraction.}
\label{fig:app-support-gains}
\end{figure}

\paragraph{RemovalBench regional outcomes.}
For Table~\mainref{tab:ablation}, external changes and stable background use the fixed regions in Eq.~\ref{eq:app-regions}, with thresholds 12 and 3 in 8-bit RGB units, respectively. These regions and image-level aggregation are shared across support choices and backends. Figure~\ref{fig:app-support-gains} reports every paired RemovalBench gain.

\begin{figure}[!t]
\centering
\includegraphics[width=\columnwidth]{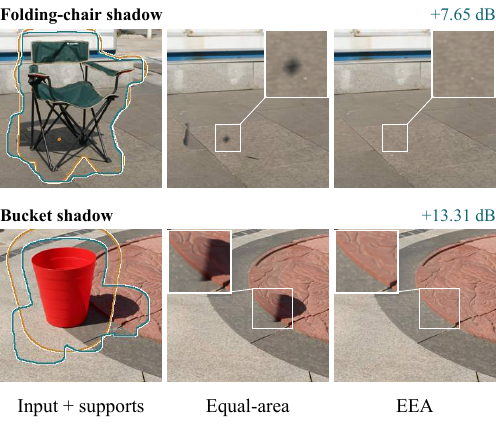}
\caption{Matched support comparisons for chair (top) and bucket (bottom) shadows. Amber/teal contours indicate equal-area/EEA supports. Identical crops and detail windows expose the effect-recovery difference; gains use the full annotated effect region.}
\label{fig:app-mechanistic-cases}
\end{figure}

\subsection{Support Placement and Reconstruction}
\label{app:mechanism-protocol}
\label{app:attribution-reconstruction}

\paragraph{Capacity-matched attribution heads.}
\label{app:matched-heads}
We compare a 6.56M-parameter convolutional head, an 18.52M-parameter capacity-matched convolutional head, and 18.42M-parameter EEA. All three start from random initialization and share frozen DINOv3 features, object masks, geometry, effect/RGB supervision, data order, and an 8,000-update budget with micro-batch two and two-step accumulation. Development IoU at threshold 0.50 selects update 7,600 for every head. This is the capacity-matched experiment summarized in Sec.~\mainref{sec:ablation}. Its checkpoints are separate from the deployed removal model and the development branch ablation in Table~\mainref{tab:effect-localization}.

On the 163-image OBER-Test set, the three heads achieve AP 0.715/0.719/0.757 and far AP 0.698/0.699/0.755, respectively. AP summarizes the pooled external-pixel precision--recall curve across thresholds; far AP evaluates pixels more than 0.15 image diagonals from the nearest object pixel. Relative to the capacity-matched head, EEA improves AP by 0.038 and far AP by 0.056, indicating stronger effect-pixel ranking, including for distant effects. At threshold 0.50, the matched convolutional head and EEA achieve IoU 0.584/0.586, precision 0.694/0.673, and recall 0.786/0.819, respectively.

\begin{table}[!t]
\begingroup
\centering\maintablestyle
\setlength{\tabcolsep}{4pt}
\setlength{\aboverulesep}{0pt}
\setlength{\belowrulesep}{0pt}
\setlength{\extrarowheight}{1pt}
\captionof{table}{Object removal on the complete 163-image OBER-Test partition. Bold and underlined values rank the methods evaluated with our protocol.}
\label{tab:app-ober-full}
\begin{tabular}{@{}>{\raggedright\arraybackslash}p{0.40\columnwidth}>{\centering\arraybackslash}p{\dimexpr0.30\columnwidth-8pt\relax}>{\centering\arraybackslash}p{\dimexpr0.30\columnwidth-8pt\relax}@{}}
\toprule
\rowcolor{cvprhead}\textbf{Method} & \textbf{PSNR}$\uparrow$ & \textbf{LPIPS}$\downarrow$ \\
\midrule
SDXL-Inpaint & 22.42 & 0.1428 \\
PowerPaint & 22.66 & 0.1030 \\
BrushNet & 21.19 & 0.1822 \\
DesignEdit & 24.63 & 0.1870 \\
CLIPAway & 22.32 & 0.1357 \\
FreeCompose & 22.77 & 0.1393 \\
Attentive Eraser & 25.70 & 0.1201 \\
RORem & 24.51 & 0.1288 \\
OmniEraser & 25.66 & 0.0546 \\
GeoRemover & 24.93 & 0.0957 \\
OmniPaint & 29.06 & 0.0521 \\
ObjectClear & \textbf{32.10} & \textbf{0.0231} \\
FLUX.1-Fill & 21.49 & 0.1099 \\
\rowcolor{cvprours}\textbf{EEA (FLUX.2)} & \underline{31.93} & \underline{0.0300} \\
\bottomrule
\end{tabular}
\endgroup
\end{table}

\paragraph{Complete OBER-Test removal.}
Table~\ref{tab:app-ober-full} compares inpainting, object-removal methods, and frozen-generator support controls on all 163 official test pairs. Each method receives the image and selected-object mask. SDXL-Inpaint, BrushNet, DesignEdit, CLIPAway, FreeCompose, Attentive Eraser, RORem, and OmniPaint results follow the object-mask setting of ObjectClear~\cite{zhao2026objectclear}, including its LPIPS protocol. Other rows use our evaluation protocol. Our complete-output evaluations use the original $512\times512$ grid and seed 22. PowerPaint uses 45 steps; OmniEraser, 28; GeoRemover, 50 per stage; FLUX.1-Fill, 50. The FLUX.2 controls share 14 steps, a 12-pixel generation margin, and six-pixel feathering. External PSNR uses official effect annotations outside the object mask.

With final editable area matched per image, learned support improves PSNR on 81\% of RemovalBench images and LPIPS on 91\%, with a mean PSNR gain of 1.39~dB. Figure~\ref{fig:app-support-gains} shows the distribution of paired gains.

\paragraph{Fixed annotated regions.}
On OBER-Test, external reconstruction is measured directly on the official effect annotation outside the object mask. Effect coverage is the fraction of those pixels covered by the final edit mask. Stable background uses Eq.~\ref{eq:app-regions}, with the same three-pixel object margin and 8-bit input--clean difference definition as the benchmark analysis. Full-image metrics and region definitions are identical for the three support controls. Every source image and mask is checked against the official test ordering. Table~\ref{tab:app-ober-full} evaluates the deployed checkpoint and frozen FLUX.2 on the complete test partition, with maximum image side 512 for this annotated diagnostic.

\paragraph{Paired OBER-Test analysis.}
Predicted support improves full-image PSNR over equal-area expansion by 2.25~dB, with gains on 85\% of test images and a 95\% image-bootstrap interval of 1.73--2.76~dB. The mean external-region gain is 5.88~dB, with gains on 93\% of images and an interval of 5.04--6.76~dB. Background MAE decreases by 0.262, with an interval of 0.148--0.396. Figure~\mainref{fig:mechanistic-analysis} relates each image's gain in external-support IoU to its external PSNR gain: Spearman $\rho=0.579$. Coverage gain gives $\rho=0.644$.

For object-mask, equal-area, and learned supports, annotated effect coverage is 0.399/0.681/0.949 and stable-background MAE is 0.110/0.682/0.420 on the 0--255 RGB scale.

\subsection{Qualitative and Cross-Method Evidence}
\label{app:additional-comparisons}
\begin{figure*}[p]
\centering
\includegraphics[width=0.88\textwidth]{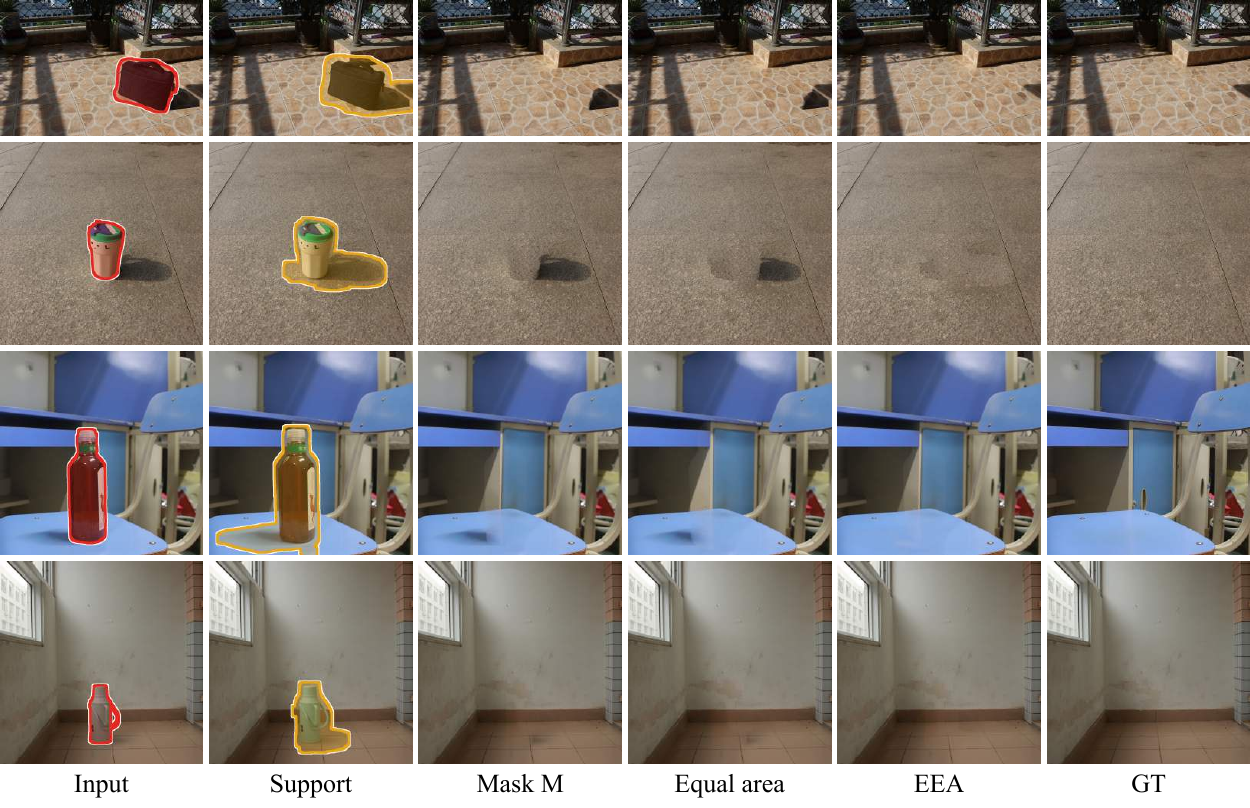}
\caption{Selected RemovalBench examples illustrating support-placement comparisons across distinct scenes. Red marks the supplied object mask and yellow marks the generation support. Object-mask, equal-area, and EEA controls share the frozen FLUX.2 generator, prompt, and sampling schedule. Table~\mainref{tab:ablation} reports the complete benchmark comparison.}
\label{fig:app-removal-ablation}
\end{figure*}

\begin{figure*}[p]
\centering
\includegraphics[width=0.88\textwidth]{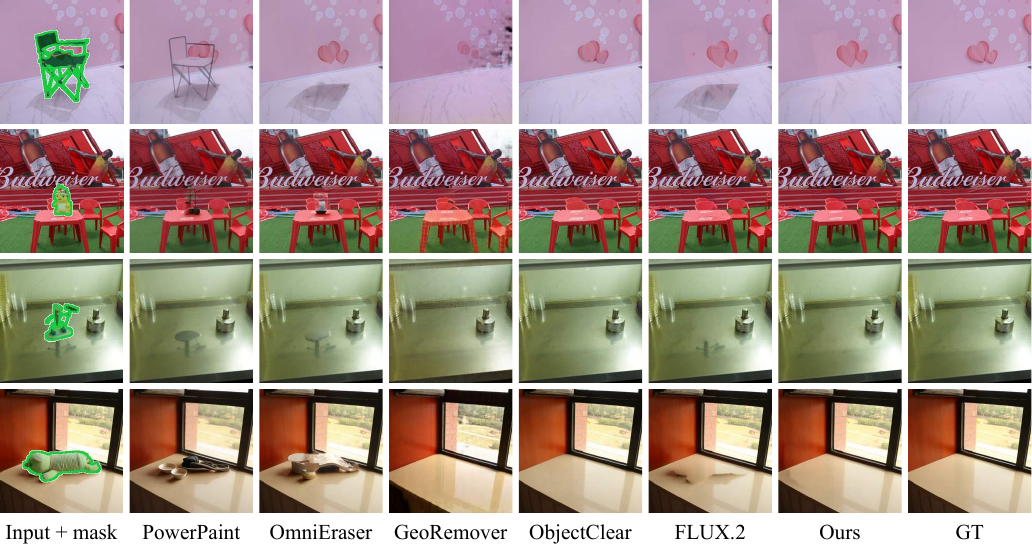}
\caption{Additional cross-method comparisons, including ObjectClear, on four distinct scenes. Green contours indicate the supplied object masks. Each row shows matched method outputs and an aligned clean plate.}
\label{fig:app-ober-comparisons}
\end{figure*}

Figure~\ref{fig:app-removal-ablation} compares the three support choices on selected RemovalBench scenes, keeping the input, generation support, and clean reference aligned with all three outputs. Figure~\ref{fig:app-ober-comparisons} expands the cross-method analysis with four additional scenes. Each row compares the same selected object, aligned removal outputs, and clean reference across methods; the scenes include patterned floors, nearby furniture, reflective metal, and a sunlit tabletop.

\subsection{Boundary Cases and Attribution Diagnostics}
\label{app:failure-modes}
The following examples illustrate attribution errors involving cross-surface effects and nearby shadows, reflections, and dark structures.

\section{Limitations and Future Work}
\label{app:limitations}

\subsection{Limitations}
The boundary cases in Sec.~\ref{app:failure-modes} illustrate ambiguity in effect ownership from a single image and object mask. A neighboring instance may cast an overlapping shadow, a dark structure may resemble an effect, and a shadow crossing a surface boundary may be missed. The localizer must identify both the affected pixels and their association with the selected object. The current field represents one selected instance without explicitly modeling competing objects or shared effects, so its threshold trades effect coverage against unnecessary edits.

Accurate effect attribution and successful reconstruction are distinct requirements. The predicted support specifies which pixels are exposed to editing; it does not guarantee that the generator removes the object, reconstructs the hidden scene correctly, or preserves every unrelated detail inside that support. Errors outside the support remain tied to the input by compositing, while errors inside it depend on the frozen reconstruction model. Finally, quantitative attribution relies on annotated OBER effects, whose boundaries may not capture every visually plausible consequence of an object. Reconstruction regions on RemovalBench and RORD-Val are defined by fixed image differences rather than exhaustive semantic effect labels. The current evidence covers these benchmarks and two frozen FLUX backends, so it does not establish robustness to all object categories, image domains, or generator families.

\subsection{Future Work}
An important direction is explicit instance-aware effect reasoning. Given a selected object and nearby instances, a model could distinguish target-owned, shared, and unrelated changes, while using long-range relations to follow effects across surfaces. Building on the preliminary single-pair diagnostic, a broader same-image target-switch evaluation could measure target-effect recovery and non-target leakage across scenes.

Support construction could also move beyond a single global threshold. Calibrated confidence or a constrained edit budget could adapt the selected region to scene uncertainty, making the cost of missed effects versus collateral edits explicit. Such strategies should be evaluated at matched editable area and paired with reconstruction metrics, since localization gains alone do not ensure better synthesis. Broader evaluation across additional object categories, real-world conditions, annotated effect sources, and independently developed frozen generators would further clarify where the spatial interface transfers and where it needs adaptation.

\ifdefined\suppbibliography
\suppbibliography
\fi

\FloatBarrier
\clearpage

\begin{figure*}[p]
\centering
\includegraphics[width=0.88\textwidth]{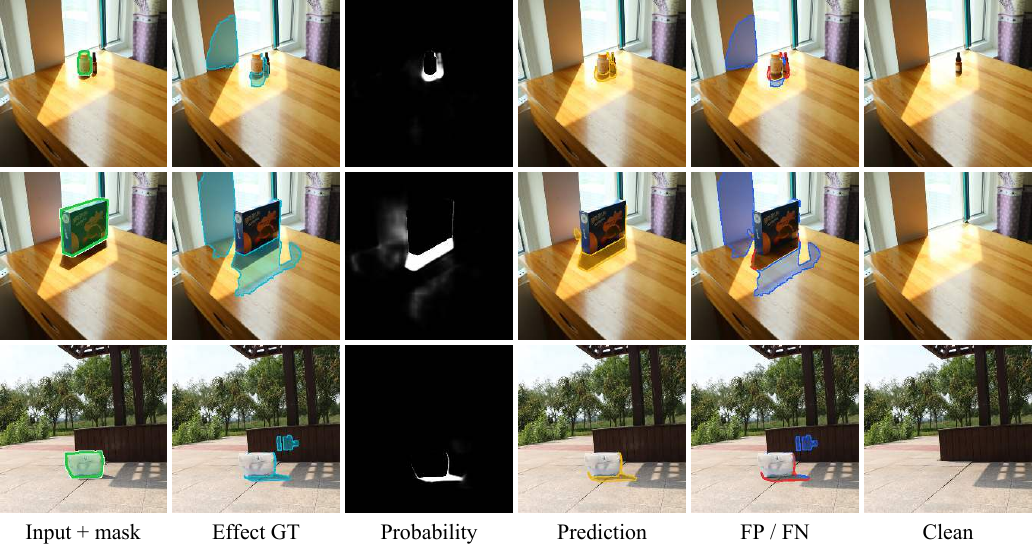}
\caption{Cross-surface omissions for three objects. Predictions concentrate near the object while missing part of the annotated shadow on a neighboring wall. Columns show the input and object mask, annotated effect, probability, prediction, false positives/negatives, and clean reference.}
\label{fig:app-ober-failures}
\end{figure*}

\begin{figure*}[p]
\centering
\includegraphics[width=0.88\textwidth]{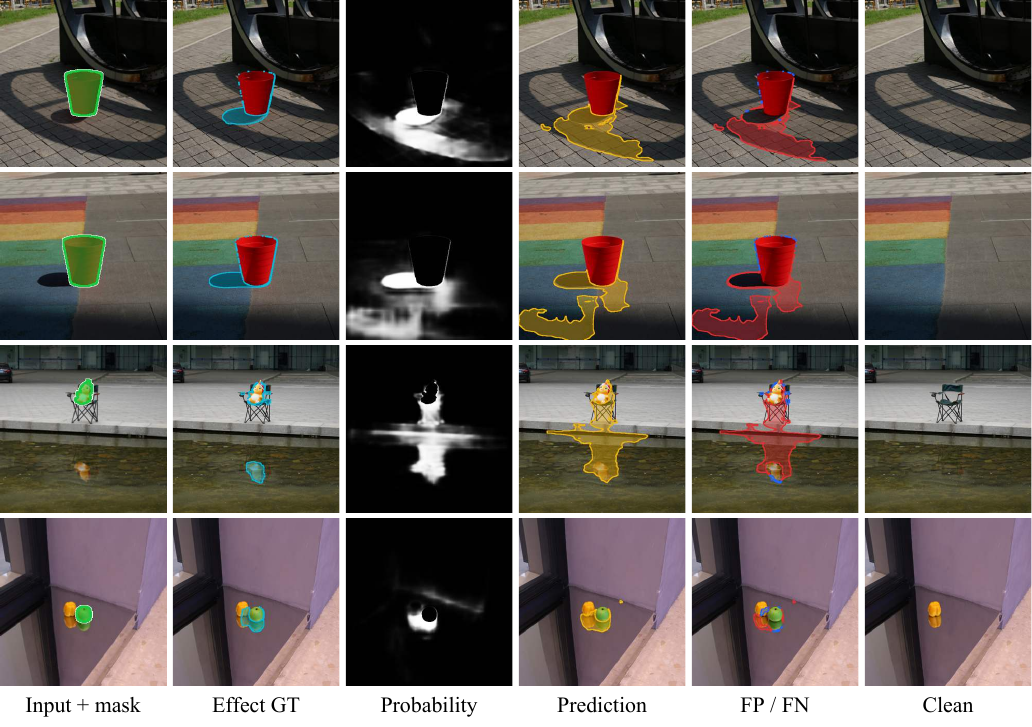}
\caption{Attribution errors across four scenes. Top to bottom: a neighboring structure's shadow is included; a dark background region is selected; reflection support extends beyond the annotated effect; a nearby instance is included. Green: selected object; cyan: annotated external effect; yellow: prediction at $\tau=0.50$. Red/blue mark false positives/negatives. Object pixels are excluded from the probability and error maps.}
\label{fig:app-ober-hard-comparisons}
\end{figure*}
\clearpage

\end{document}